\documentclass[10pt]{article}
\usepackage[T1]{fontenc}
\usepackage[utf8]{inputenc}
\usepackage{arxiv}

\usepackage{amsmath,amssymb,graphicx,booktabs,multirow,adjustbox,pifont}
\usepackage[table]{xcolor}
\usepackage[font=small,labelfont=bf]{caption}
\usepackage{subcaption}
\newcommand{\yes}{\textcolor{green!60!black}{\ding{51}}}
\newcommand{\no}{\textcolor{red!75!black}{\ding{55}}}
\definecolor{c_ceiling}{RGB}{220, 45, 45}
\definecolor{c_floor}{RGB}{ 40,160, 40}
\definecolor{c_wall}{RGB}{155,210,225}
\definecolor{c_window}{RGB}{115,155,210}
\definecolor{c_chair}{RGB}{195,200, 75}
\definecolor{c_bed}{RGB}{255,180,110}
\definecolor{c_sofa}{RGB}{140,105,180}
\definecolor{c_table}{RGB}{ 25,110,180}
\definecolor{c_tvs}{RGB}{150,180, 55}
\definecolor{c_furniture}{RGB}{255,140,  0}
\definecolor{c_objects}{RGB}{195,180,220}

\newsavebox{\scorebox}
\newcommand{\best}[1]{\sbox{\scorebox}{#1}\resizebox{\wd\scorebox}{\ht\scorebox}{\textbf{#1}}}
\newcommand{\csq}[1]{\textcolor{#1}{\rule{2.8mm}{2.8mm}}}
\newcolumntype{C}[1]{>{\centering\arraybackslash}p{#1}}
\newcommand{\groupheader}[2]{\multicolumn{#1}{l}{\textit{#2}}\\\midrule}
\newcommand{\occstyle}{\centering\fontsize{8}{9.5}\selectfont\setlength{\tabcolsep}{2.35pt}\renewcommand{\arraystretch}{1.05}}

\usepackage{microtype}
\usepackage{placeins}
\usepackage[numbers,sort&compress]{natbib}
\usepackage[hidelinks]{hyperref}
\hypersetup{
    pdftitle={Normal-Guided Seeding and Selective Gaussian Mapping for Training-Free Open-Vocabulary 3D Occupancy Prediction},
    pdfauthor={Shizhang Fang, Jianming Wei, Qi Zheng},
    pdfkeywords={Open-vocabulary occupancy prediction, Training-free perception, 3D Gaussian splatting}
}
\renewcommand{\shorttitle}{NS-Occ}
\renewcommand{\headeright}{Preprint}
\renewcommand{\undertitle}{A Preprint}
\title{Normal-Guided Seeding and Selective Gaussian Mapping for Training-Free Open-Vocabulary 3D Occupancy Prediction}
\author{%
 Shizhang Fang$^{1,2}$ \qquad Jianming Wei$^{1,2,*}$ \qquad Qi Zheng$^{3,*}$\\[5pt]
 \normalfont\small $^1$Shanghai Advanced Research Institute, Chinese Academy of Sciences, China\\
 \normalfont\small $^2$University of Chinese Academy of Sciences, China\\
 \normalfont\small $^3$College of Electronics and Information Engineering, Shenzhen University, China\\[3pt]
 \normalfont\small $^*$Corresponding authors. Contact: \href{mailto:qiz@szu.edu.cn}{\texttt{qiz@szu.edu.cn}}%
}
\date{}

\begin{document}
\maketitle
\begin{abstract}
Training-free open-vocabulary 3D occupancy prediction enables robots to map unfamiliar indoor spaces and locate objects by name without collecting training data for each new environment.
Learned occupancy predictors can struggle to generalize when room layouts, viewpoints or sensors differ from those in the training data.
Fitting Gaussians directly to an RGB-D sequence reduces this dependence on training data, but the resulting map can miss object interiors and falsely mark narrow gaps as occupied where Gaussian responses overlap.
To address these issues,
we propose \mbox{NS-Occ}, a training-free framework for open-vocabulary 3D occupancy prediction. In this framework, Normal-Guided Interior Seeding (NIS) pairs each eligible surface Gaussian with an interior Gaussian along the local inward normal. This placement extends coverage into the object without shifting the sample along the estimated surface.
To suppress spurious occupancy caused by Gaussian responses from adjacent objects, we propose Selective Gaussian Occupancy Mapping (SGOM), which requires stronger geometric support when class evidence is diffuse.
It assigns labels to retained voxels separately by opacity-weighted voting. During online mapping, SGOM reuses optimized parameters across overlapping windows and limits updates to new, revised or nearby keyframes to reduce redundant computation. Compared with existing state-of-the-art results, \mbox{NS-Occ} improves IoU and mIoU by 2.09 and 0.99 percentage points on ReplicaOcc and by 1.86 and 1.07 points on EmbodiedOcc-ScanNet, respectively. Across 137 ScanNet sequences, selective updates reduce the mean time spent updating Gaussians per scene by 59.4\% relative to full-window optimization while maintaining prediction accuracy. We have released the source code at
\mbox{\url{https://github.com/encounter7777/NS-Occ}}.
\end{abstract}

\section{Introduction}

As embodied AI and mobile robotics advance, researchers are increasingly interested in how agents perceive their surroundings, navigate and perform tasks autonomously in complex indoor environments. To find and approach a target in an unfamiliar scene, an agent must recognize the objects around it, determine their spatial extent and identify where it can move~\cite{jiang2026eik}. Indoor semantic occupancy prediction represents scene geometry and semantics in a single 3D grid by identifying empty voxels and assigning a semantic category to each occupied voxel~\cite{song2017semantic,fang2026dual}. Real indoor scenes, however, often contain objects whose categories fall outside the training annotations~\cite{sun2026ov}. Even when a closed-set predictor accurately recovers the shape of such an object, its fixed set of labels makes it difficult to locate the object by name. Therefore, open-vocabulary occupancy prediction has emerged, enabling
users to specify categories through text and agents to locate objects beyond the training vocabulary~\cite{zhang2025clip,zhou2026monocular}.

Generalization to new categories and scenes requires both recognizing unfamiliar objects in images and inferring their spatial extent from partial views. Supervised scene completion methods learn how visible structure relates to occluded regions from dense voxel annotations~\cite{song2017semantic,lu2025geometry,wang2024unleashing}. When the same annotations supervise geometric completion and semantic classification, extending the vocabulary typically requires labeling voxels of the new categories. LegoOcc~\cite{zhou2026monocular} separates the two tasks by learning geometry from binary occupancy labels and aligning Gaussian features with language for open-vocabulary queries. This removes the need for 3D semantic labels but still requires the occupancy state of each annotated voxel. Self-supervised methods dispense with 3D labels by reconstructing multiview images in GaussianOcc~\cite{gan2025gaussianocc} or features from a pretrained vision model in GaussTR~\cite{jiang2025gausstr}. Both approaches still learn an occupancy predictor from training sequences.
When a robot encounters unfamiliar room layouts, viewpoints or sensors, the relationships learned from those sequences may transfer poorly~\cite{jiang2026freeocc}.

\begin{figure}[htbp]
    \centering
    \includegraphics[width=\linewidth]{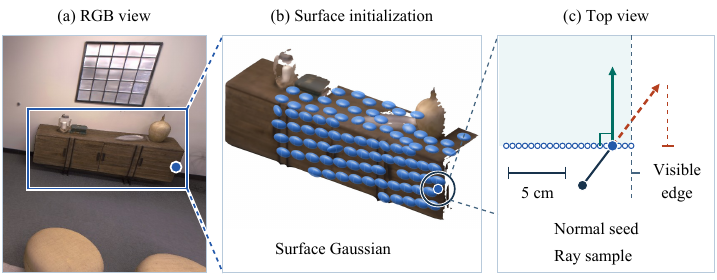}
    \caption{Illustration of sampling near a cabinet edge. (a) The blue point marks pixel $(1072,346)$ in frame 0 of Replica room0. (b) Enlarged ellipsoids show surface Gaussians on the fused mesh. Their initial isotropic scale is $1$\,cm. (c) Schematic top view based on the measured viewing ray and local normal at this pixel. The angle between them is $37.16^\circ$. For equal $8$\,cm steps, the ray sample shifts laterally by $4.83$\,cm and projects past the last visible point on the panel.}
    \label{fig:1}
\end{figure}

To address the mismatch between training and deployment conditions, training-free methods use multiview consistency to fit a map directly to the incoming sequence, without requiring a separate training set for the target environment. FreeOcc~\cite{jiang2026freeocc} applies this approach to open-vocabulary indoor occupancy prediction from RGB-D video.
Given an RGB-D sequence, it back-projects pixels into surface Gaussians using depth and camera poses, attaches class scores from a pretrained open-vocabulary segmentation model and optimizes the scene by minimizing multiview rendering errors.
Two problems arise when converting this surface representation into a volume. First, the map can miss occupied voxels inside objects.
Depth measurements locate only the first visible surface along each ray, and Gaussians near an opaque surface dominate the rendered color. Different distributions of Gaussians behind that surface can therefore produce nearly identical images. Even a map that renders the surface accurately may leave interior voxels with too little Gaussian support to count as occupied.
Second, the map can fill narrow gaps between objects. FreeOcc~\cite{jiang2026freeocc} decides occupancy from the total Gaussian response.
Increasing Gaussian scales to reach farther inside an object also increases overlap in nearby gaps, where the combined response can exceed the occupancy threshold.

To recover missing volume and distinguish it from nearby free space,
GPOcc~\cite{zhou2026generalizing} extends coverage by placing additional Gaussians along the viewing ray beyond the measured depth. In terms of voxelization, SplatSSC~\cite{qian2026splatssc} multiplies the occupancy probability by the probability of each class given occupancy. Comparing each resulting joint probability with the probability of empty space allows semantic evidence to influence occupancy. However, applying these strategies directly to training-free RGB-D mapping raises two issues.

First, the viewing ray can place a sample outside the object. For a fixed step length, a more oblique ray moves the sample a shorter distance into the object and a longer distance along the surface. Because each new Gaussian inherits the class scores of its source pixel, this lateral displacement can carry class evidence past a visible edge (Fig.~\ref{fig:1}). A step along the local inward normal preserves the full inward offset without shifting the center in the estimated tangent plane. Second, directly assigning the class with the highest joint probability can give too much weight to small Gaussians. A narrow Gaussian can dominate the local density mixture even when its opacity is low. The concentration of this distribution can help identify ambiguous voxels, yet the dominant class may receive little support from the Gaussians that account for most of the occupancy response. Beyond prediction accuracy, we also examined the cost of updating the map, since training-free methods fit a new map online for each RGB-D sequence. We observed that consecutive optimization windows often share several keyframes. Even when the observations and poses of these keyframes have barely changed, full-window optimization repeatedly adjusts their Gaussians. Once the map extends into object interiors, this redundant computation affects both surface and interior Gaussians.

To address these issues, we introduce \textbf{NS-Occ}, a training-free method for open-vocabulary 3D occupancy prediction from RGB-D sequences. Normal-Guided Interior Seeding (NIS) retains each surface Gaussian and adds a partner along the inward normal wherever depth is locally continuous and the normal has a well-defined orientation. Selective Gaussian Occupancy Mapping (SGOM) determines which Gaussians to update online and which voxels to retain in the final grid. It reuses optimized parameters and selects new, revised or nearby keyframes within the current window. At voxelization, all valid keyframes contribute to the grid. Drawing on the conditional class model of SplatSSC, SGOM compares the highest joint foreground probability with the probability of empty space to decide occupancy. It retains the opacity-weighted vote for labeling occupied voxels.

Our contributions are as follows.
\begin{itemize}
\item We propose Normal-Guided Interior Seeding (NIS) by decomposing a ray step into normal and tangential components. It retains the surface Gaussian and places its partner along the local inward normal, which avoids the tangential shift that can carry class evidence across an object boundary.
\item We propose Selective Gaussian Occupancy Mapping (SGOM), which reuses optimized keyframe states and focuses online updates on new or revised keyframes and those that cover the region near the camera. It helps suppress spurious occupancy in gaps while preserving the original opacity-weighted class vote for retained voxels.
\item
Compared with FreeOcc, NS-Occ improves IoU and mIoU by 2.09 and 0.99 percentage points on ReplicaOcc (relative gains of 3.76\% and 4.74\%) and by 1.86 and 1.07 points on EmbodiedOcc-ScanNet (5.41\% and 6.76\%). On 137 ScanNet sequences, SGOM accelerates Gaussian updates by a factor of 2.46 over full-window optimization while maintaining accuracy.
\end{itemize}

\section{Related Work}
\subsection{Open-Vocabulary Occupancy Prediction}
Indoor occupancy methods differ in how they infer geometry beyond visible surfaces and how they assign semantic labels to that geometry. SSCNet~\cite{song2017semantic} learns both from depth images paired with dense 3D annotations. In a sequence, a surface hidden in one view may become visible in another. EmbodiedOcc~\cite{wu2025embodiedocc} uses each new view to refine the visible portion of a global Gaussian map, while TGSFormer~\cite{qian2026tgsformer} weights observations by confidence during fusion. These updates improve the geometric estimate across views, but the semantic labels available to a closed-set predictor remain fixed by its training vocabulary.

Open-vocabulary methods decouple the query vocabulary from the supervision used to recover geometry. OpenScene~\cite{peng2023openscene} fuses language-aligned image features at 3D points, enabling text queries on observed surfaces. LegoOcc~\cite{zhou2026monocular} extends such queries to a volume by learning geometry from binary occupancy labels and associating language-aligned features with Gaussians. For methods that fit geometry directly from a test sequence, the observations themselves supply geometric constraints. TT-Occ~\cite{zhang2026test} takes this approach in driving scenes. In indoor scenes, FreeOcc~\cite{jiang2026freeocc} obtains class scores from a pretrained segmentation model and fits the Gaussian map directly to the input sequence. We study the RGB-D setting of FreeOcc, where several Gaussian configurations behind a visible surface can reproduce the same observations yet imply different occupied volumes.

\subsection{Gaussian Initialization and Online Optimization}
Gaussian mapping systems use rendering errors to refine geometry across views~\cite{kerbl20233d,matsuki2024gaussian}. SplaTAM~\cite{keetha2024splatam} identifies missing surface coverage from rendered silhouettes, and SGAD-SLAM~\cite{hu2026sgad} refines depth along viewing rays. Occupancy prediction also requires placing samples behind the measured surface. GPOcc~\cite{zhou2026generalizing} extends the viewing ray to initialize additional Gaussians, tying the direction of this extension to the camera pose. EmbodiedOcc++~\cite{wang2025embodiedocc++} uses local plane normals to constrain the motion of existing Gaussians during refinement. NIS uses the normal at initialization. It retains the measured surface point and places a second Gaussian inward along the normal, so that an oblique view does not introduce a tangential offset.

Consecutive frames often cover much of the same region, allowing streaming methods to reuse previous estimates and reduce repeated computation. S2GO~\cite{park2026s2go} propagates sparse queries across frames, while EmbodiedOcc++~\cite{wang2025embodiedocc++} prioritizes uncertain Gaussians in overlapping regions. In our map, a pose correction moves all Gaussian pairs from the affected keyframe together. SGOM therefore reuses fitted parameters by keyframe and selects whole keyframes for optimization. A spatial block index inspired by voxel hashing~\cite{niessner2013real} identifies nearby observations, while new or revised keyframes within the temporal window enter the update even outside the queried region.

\subsection{Gaussian-to-Occupancy Conversion}
Online mapping methods such as EmbodiedSplat~\cite{lee2026embodiedsplat} and OnlinePG~\cite{zhai2026onlinepg} update the semantic information attached to a 3D map as observations accumulate. Converting this map to a semantic grid raises a further question. How should the class evidence from several Gaussians influence the decision to mark a voxel as occupied? GaussianFormer~\cite{huang2024gaussianformer} aggregates local Gaussian responses to predict voxel states. GaussianFormer-2~\cite{huang2025gaussianformer} models occupancy through probabilistic superposition and estimates semantics with a Gaussian mixture. SplatSSC~\cite{qian2026splatssc} combines occupancy probability with a conditional class distribution to obtain a joint prediction over foreground classes and empty space.

In FreeOcc~\cite{jiang2026freeocc}, the total geometric response determines occupancy, and an opacity-weighted vote assigns the class. In narrow gaps, responses from adjacent objects can accumulate even when their class scores disagree. SGOM adapts the joint probabilities of SplatSSC to decide which voxels to retain. For a fixed occupancy probability, a diffuse class distribution lowers the probability of the leading foreground class relative to empty space. For retained voxels, SGOM preserves the opacity-weighted vote, so semantic disagreement can affect the occupancy boundary without changing how the mapper assigns labels.

\section{Method}
\begin{figure}[htbp]
    \centering
    \includegraphics[width=\linewidth]{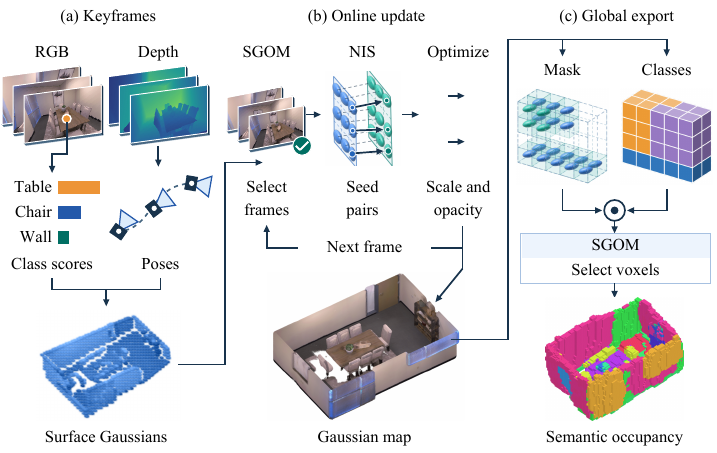}
    \caption{Overview of our NS-Occ framework. (a) Frames 1125, 1250 and 1500 of Replica room2 illustrate the inputs. Pixel scores supply semantics, while depth and camera poses locate surface Gaussians. (b) SGOM selects keyframes, NIS seeds interior Gaussians and the optimizer fits scales and opacities. The blue shell depicts back-projected RGB-D observations. The center view shows surface and interior Gaussians initialized from 201 RGB-D frames of room2 using the recorded camera poses. We omit the ceiling to show the interior. (c) The occupancy mask filters class votes from all valid keyframes. The lower right shows the NS-Occ prediction for the same scene.}
    \label{fig:2}
\end{figure}

\paragraph{Task and overview.}
Given an RGB-D sequence, camera intrinsics $K$ and a vocabulary of $C$ foreground classes, we predict a label $\hat y(v)\in\{0,\ldots,C\}$ at each voxel center $v$ in a global grid. Label 0 denotes empty space. Figure~\ref{fig:2} shows how the mapper combines observations across frames. Normal-Guided Interior Seeding (NIS) converts a locally smooth depth measurement into a pair of Gaussians. Selective Gaussian Occupancy Mapping (SGOM) optimizes these pairs in active keyframes and uses all valid keyframes to predict the final grid. We then derive how the position and class scores of an added sample jointly affect a voxel's occupancy.

\subsection{Semantic Gaussian representation}

We represent the scene as a set of anisotropic 3D Gaussians~\cite{kerbl20233d}. Following FreeOcc~\cite{jiang2026freeocc}, we attach a vector of foreground class scores to each Gaussian. We write the attributes of Gaussian $i$ and its spatial covariance as
\begin{gather}
 g_i=(\boldsymbol\mu_i,R_i,\boldsymbol\sigma_i,\alpha_i,\mathbf c_i^{\rm rgb},\mathbf s_i), \label{eq:gaussian}\\
 \Sigma_i=R_i\operatorname{diag}(\boldsymbol\sigma_i^2)R_i^\top . \label{eq:covariance}
\end{gather}

The center $\boldsymbol\mu_i$, rotation $R_i$ and three positive scales $\boldsymbol\sigma_i$ specify the position, orientation and extent of the ellipsoid. During mapping, the renderer projects each ellipsoid into the image and composites its color $\mathbf c_i^{\rm rgb}$ using its projected footprint and opacity $\alpha_i$. At voxelization, the same geometry determines where the class scores $\mathbf s_i\in\mathbb R^C$ contribute to the grid.

\paragraph{Linking Gaussians to observations.}

We use FreeOcc's DROID-SLAM backbone~\cite{teed2021droid} to estimate keyframe poses and filtered depths. For pixel $u$ with homogeneous coordinates $\tilde u$, axial depth $z$ and camera-to-world pose $(R_t^{\rm cam},\mathbf c_t)$, the measured surface point is
\begin{equation}
 \mathbf x_t(u)=R_t^{\rm cam}(zK^{-1}\tilde u)+\mathbf c_t .
 \label{eq:backprojection}
\end{equation}
Each valid static pixel initializes a surface Gaussian at $\mathbf x_t(u)$ with the observed RGB value and the scores from a frozen Trident segmenter~\cite{shi2025harnessing}. We call the collection of surface samples from keyframe $t$ an \emph{anchor}. A pose correction moves the entire anchor, whereas a depth correction changes the back-projection of an individual pixel. We therefore identify each sample by $(t,u)$ and use the same index for its interior partner.

\subsection{Normal-Guided Interior Seeding (NIS)}
A second Gaussian can extend support behind a visible face, but its direction determines whether it also extends past the edge. We analyze this displacement in the local tangent plane and use the resulting geometry to place the new center.

\paragraph{Lateral displacement.}
Let $\mathbf r=(\mathbf x-\mathbf c_t)/\|\mathbf x-\mathbf c_t\|$ be the viewing direction at a surface point and $\mathbf n$ the unit normal pointing away from the camera. For an angle $\theta$ between them, a ray step of length $\delta$ decomposes as
\begin{gather}
 \delta\mathbf r=\delta\cos\theta\,\mathbf n+\delta(\mathbf r-\cos\theta\,\mathbf n), \label{eq:raystep}\\
 \|\delta(\mathbf r-\cos\theta\,\mathbf n)\|=\delta\sin\theta . \label{eq:drift}
\end{gather}
Suppose the visible face ends a distance $d$ from $\mathbf x$ along the projected ray. The ray sample projects past that edge when $\delta\sin\theta>d$. In Fig.~\ref{fig:1}, the lateral displacement is $8\sin(37.16^\circ)\approx4.83$\,cm. A step along the estimated normal leaves the projection at $\mathbf x$ in the estimated plane. It also reaches $\delta(1-\cos\theta)$ farther along that normal than the ray step.

\begin{figure}[htbp]
    \centering
    \includegraphics[width=\linewidth]{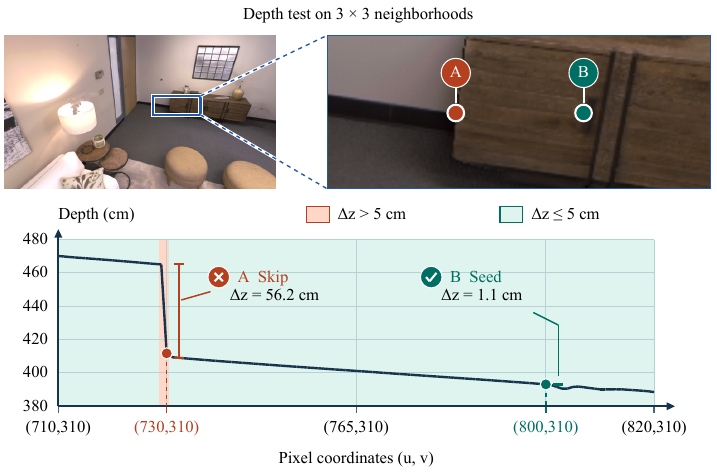}
    \caption{Depth continuity test. The inset enlarges the blue box in frame 0 of Replica room0. The depth profile follows row 310. The horizontal axis gives zero-based pixel coordinates $(u,v)$ (column, row) from the top left. Shading indicates whether the depth range $\Delta z$ in each $3\times3$ neighborhood exceeds 5\,cm. The red band marks columns 729 and 730, which exceed the threshold. Green indicates that the depth test passes. A $(730,310)$ exceeds the 5\,cm limit (56.2\,cm), whereas B $(800,310)$ passes (1.1\,cm).}
    \label{fig:3}
\end{figure}

\begin{figure}[htbp]
    \centering
    \includegraphics[width=\linewidth]{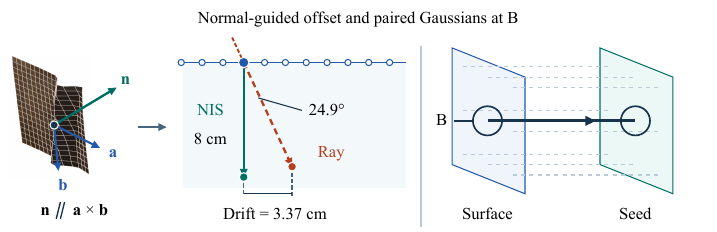}
    \caption{Illustration of interior seeding at B. Two local tangents define the inward normal (left). For an 8\,cm step, sampling along the ray produces 3.37\,cm of lateral displacement, whereas sampling along the normal preserves the projection on the tangent plane (center). The dark arrow connects the surface and interior Gaussians at B (right).}
    \label{fig:4}
\end{figure}

\paragraph{Estimating the local plane.}
A candidate needs nine valid static depths in its $3\times3$ neighborhood with a range of at most $5$\,cm. This test excludes holes and sharp depth jumps before we estimate the normal. We form unit tangents $\mathbf a$ and $\mathbf b$ from the right-minus-left and lower-minus-upper differences of the back-projected points. Let $\mathbf m=\mathbf a\times\mathbf b$. Orienting the normal away from the camera gives
\begin{gather}
 \mathbf n=\operatorname{sign}(\mathbf m^\top\mathbf r)\frac{\mathbf m}{\|\mathbf m\|}, \label{eq:normal}\\
 \mathbf x_{\rm in}=\mathbf x+\delta\mathbf n, \label{eq:seed}\\
 \delta=\min(0.03z,\,0.08\,\mathrm m). \label{eq:offset}
\end{gather}
We skip candidates for which the tangent plane or the inward direction is ill-defined. The offset grows with axial depth until it reaches $8$\,cm at approximately $2.67$\,m. Figure~\ref{fig:3} shows two candidates on a single depth profile. The $56.2$\,cm jump at A excludes that sample, whereas the $1.1$\,cm range at B admits a pair. Figure~\ref{fig:4} shows how the local normal determines the position of the interior Gaussian.

\paragraph{Preserving a pair through pose corrections.}
The surface and interior Gaussians share the color and class scores of their source pixel but have independent scales and opacities. When SLAM revises a pose or depth, we recompute the interior center using Eq.~\eqref{eq:seed} so that it follows the surface.

\subsection{Selective Gaussian Occupancy Mapping (SGOM)}
SGOM reuses the parameters of Gaussian pairs shared by successive windows to avoid redundant optimization. During mapping, Gaussians from a keyframe share a pose, so we update them as a group based on the keyframe's state and spatial coverage. At voxelization, we restore all valid anchors and use the class distribution at each voxel to assess overlapping responses. Observations skipped during an online update thus remain available for the final prediction.

\subsubsection{Online anchor selection and optimization}

\paragraph{Choosing the active keyframes.}
To find nearby observations, we divide space into blocks of side $b=1$\,m. For anchor $t$, we cache the set $\mathcal B_t$ of block indices $\lfloor\mathbf x/b\rfloor$ occupied by its surface points. Within the ten most recent keyframes $\mathcal W$, a change in keyframe data triggers a rebuild. Let $\mathcal D$ collect all new and rebuilt anchors. Around the latest camera center $\mathbf c$, the query $\mathcal Q$ spans block indices from $\lfloor(\mathbf c-3\,\mathrm m)/b\rfloor$ through $\lfloor(\mathbf c+3\,\mathrm m)/b\rfloor$ on each axis. We update
\begin{equation}
 \mathcal A=\mathcal D\ \cup\ \{t\in\mathcal W:\mathcal B_t\cap\mathcal Q\ne\varnothing\}.
 \label{eq:active}
\end{equation}
A single intersecting block selects the entire anchor so that the surface and interior Gaussians of a keyframe can jointly explain its observed image. Pose or depth corrections can move distant Gaussians, so we include new and rebuilt anchors even outside the query region. In compact scenes the query may cover the entire window. The limit of five iterations per update still bounds the optimization cost in this case.

\paragraph{Joint optimization.}
We render both members of each pair into every selected view. The accumulated opacity $A_t(u)$ weights the color residual at pixel $u$, giving less influence to rays with little map coverage. With observed image $I_t$ and rendered image $\hat I_t$, we minimize FreeOcc's photometric objective
\begin{equation}
 \mathcal L_{\rm RGB}=\frac{1}{|\mathcal A|}\sum_{t\in\mathcal A}
 \frac{\sum_u A_t(u)\|\hat I_t(u)-I_t(u)\|_1}
 {\max(0.1,\sum_u A_t(u))}.
 \label{eq:loss}
\end{equation}
Only log scales and opacity logits receive gradient updates. Color, rotation and class scores stay fixed within the update. FreeOcc shifts the surface center toward the camera by half its largest scale, capped at $1$\,m. The interior center stays at $\mathbf x_{\rm in}$ in Eq.~\eqref{eq:seed}.

\subsubsection{Semantic voxel selection}\label{sec:readout}

Once the sequence ends, we assemble all valid anchors, including those outside the last window, and recompute the interior centers from the final geometry. Where adjacent objects overlap in Gaussian support, their responses can add up even if they favor different classes. We use two statistics of this neighborhood to decide whether to retain a voxel and which label to assign.
\paragraph{The geometric vote.}
Let $\mathcal N(v)$ be the set of Gaussian indices in the neighborhood of voxel center $v$, and let $\mathbf d_i=v-\boldsymbol\mu_i$. Following the Gaussian model of FreeOcc~\cite{jiang2026freeocc}, we define the spatial response $\phi_i(v)$ and the opacity-weighted contribution $h_i(v)$ for each $i\in\mathcal N(v)$ as
\begin{equation}
 \phi_i(v)=\exp\!\left(-\tfrac12\mathbf d_i^\top\Sigma_i^{-1}\mathbf d_i\right),
 \qquad h_i(v)=\alpha_i\phi_i(v). \label{eq:response}
\end{equation}
Here $\alpha_i$ is the learned opacity of Gaussian $i$. Gaussians outside $\mathcal N(v)$ contribute zero. The Gaussian-to-occupancy (G2O) conversion uses the same $h_i(v)$ to compute the occupancy probability $p(v)$ and to weight the score $s_{ik}$ of class $k$ in the foreground vote.
\begin{gather}
 p(v)=1-\exp\!\left(-\sum_{i\in\mathcal N(v)} h_i(v)\right), \label{eq:occupancy}\\
 y_{\rm G}(v)=\arg\max_{1\leq k\leq C}\sum_{i\in\mathcal N(v)} h_i(v)\,s_{ik}. \label{eq:geo}
\end{gather}
The original mask $M_0=\{v:p(v)>0.5\}$ depends only on the total geometric contribution. We omit the argument $v$ when the voxel is clear from context.

\begin{figure}[htbp]
    \centering
    \includegraphics[width=\linewidth]{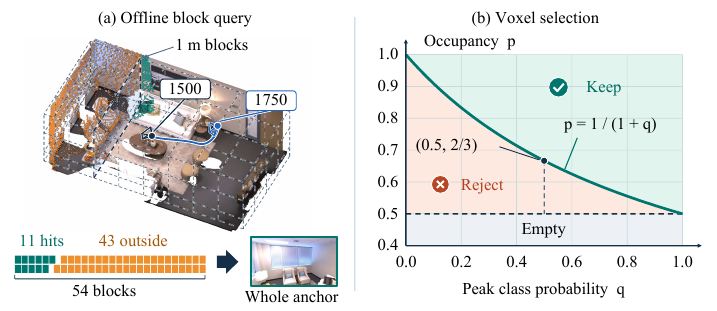}
    \caption{Selecting anchors and voxels. (a) In an offline example without the temporal window, a query at frame 1750 hits 11 of the 54 one-meter blocks of frame 1500. A single hit suffices to admit the entire anchor. (b) Only points strictly above the curve retain $y_{\rm G}$. The dashed horizontal line marks the original threshold.}
    \label{fig:5}
\end{figure}

\paragraph{A threshold determined by class concentration.}
Following SplatSSC~\cite{qian2026splatssc}, we estimate a class distribution conditional on occupancy. We scale each score vector by $\lambda$ before applying softmax. Each Gaussian contributes to the mixture according to its density at $v$. The weight accounts for both the spatial response in Eq.~\eqref{eq:response} and the Gaussian volume, independently of opacity.
\begin{gather}
 w_i=\frac{\phi_i(v)}{\sqrt{\det \Sigma_i}}, \label{eq:weight}\\
 q_k=\frac{\sum_i w_i[\operatorname{softmax}(\lambda\mathbf s_i)]_k}{\sum_i w_i}, \label{eq:cond}\\
 q=\max_k q_k . \label{eq:peak}
\end{gather}
When the total weight vanishes we use $q_k=1/C$. Empty space has probability $1-p$, and the most probable foreground class has joint probability $pq$. We resolve ties in favor of empty space.
\begin{gather}
 M_1=\{v\in M_0:p(v)q(v)>1-p(v)\}, \label{eq:mask}\\
 \hat y(v)=
 \begin{cases}
 y_{\rm G}, & v\in M_1,\\
 0, & \text{otherwise}.
 \end{cases} \label{eq:keep}\\
 pq>1-p\ \Longleftrightarrow\ p>\frac{1}{1+q}. \label{eq:threshold}
\end{gather}
The peak $q$ sets the threshold, while $y_{\rm G}$ supplies the label for every retained voxel. This preserves the opacity weighting of the class vote even when a narrow Gaussian dominates the density mixture. For example, at $p=0.6$ a voxel passes with $q=0.8$ and fails with $q=0.5$ (Fig.~\ref{fig:5}).

\subsection{How an interior sample changes occupancy}
Write $H=\sum_i h_i$. Equation~\eqref{eq:threshold} requires $H>\log(1+1/q)$. Hold the existing Gaussians fixed and add one sample with response $h$ at the query voxel. If the new peak conditional probability is $q'$, a previously empty voxel becomes occupied exactly when
\begin{equation}
 h>\log(1+1/q')-H .
 \label{eq:added}
\end{equation}
If the original mixture has positive total weight and the new sample matches its distribution, $q'=q$. All of $h$ then contributes to the margin above threshold. If the peak falls from 1 to $1/2$, the threshold rises from $\log 2$ to $\log 3$. In this case the sample must contribute more than $\log(3/2)$ just to increase the margin. The same geometric response can thus reinforce a coherent region and leave an ambiguous voxel below threshold.

\section{Experiments}
\subsection{Evaluation protocol}
\paragraph{Datasets.} We evaluated NS-Occ on all eight synthetic scenes in ReplicaOcc~\cite{straub2019replica,jiang2026freeocc} and 137 real RGB-D sequences in EmbodiedOcc-ScanNet~\cite{dai2017scannet,wu2025embodiedocc}. Each sequence produced a single global prediction on an $8$\,cm grid. ReplicaOcc constructs its reference grid by propagating labels within one voxel of back-projected observations~\cite{jiang2026freeocc}.

\paragraph{Alignment.} SLAM processed the frames in temporal order. For evaluation, we fitted a similarity transform to the estimated and reference camera centers~\cite{umeyama1991least}. We transformed the Gaussian centers, orientations and scales into benchmark coordinates before querying the grid. Occupancy labels entered at scoring.

\paragraph{Metrics.}
We exclude unknown voxels (label 255) and pool true positives (TP), false positives (FP) and false negatives (FN) over matched scenes. For geometric intersection over union (IoU), all foreground classes count as occupied. For semantic mean IoU (mIoU), we compute counts separately for each category $k$ and average over the evaluation set $\mathcal C$.
\begin{equation}
 \mathrm{IoU}=\frac{\mathrm{TP}}{\mathrm{TP}+\mathrm{FP}+\mathrm{FN}},\qquad
 \mathrm{mIoU}=\frac{1}{|\mathcal C|}\sum_{k\in\mathcal C}
 \frac{\mathrm{TP}_k}{\mathrm{TP}_k+\mathrm{FP}_k+\mathrm{FN}_k}.
\end{equation}
Equation~\eqref{eq:cond} uses all 101 foreground classes on ReplicaOcc and all 11 on ScanNet. Following FreeOcc, we report ReplicaOcc mIoU over the eight classes shared with ScanNet and ScanNet mIoU over all 11 classes.

\paragraph{Implementation.}
We use Trident~\cite{shi2025harnessing} to extract pixel-level semantic scores from each RGB keyframe. We store the scores before softmax and set $\lambda=40$ in Eq.~\eqref{eq:cond}, following the model's native scaling. Equation~\eqref{eq:geo} uses the original scores.

We use 20 iterations for full-window updates and the sampling comparisons. With online anchor selection, SGOM runs at most five iterations per update using all selected views. For voxel width $a$, both aggregation branches use a search radius of $\min(2,\lceil3\max_j\sigma_{ij}/a\rceil)$ voxels. Appendix~\ref{app:implementation} details Gaussian initialization, anchor caching and optimizer settings.

\subsection{Comparison with existing methods}
Tables~\ref{tab:replica} and~\ref{tab:scannet} group methods by training supervision. NS-Occ achieves the highest IoU and mIoU among the training-free RGB-D methods listed on both benchmarks. Compared with the published RGB-D results of FreeOcc~\cite{jiang2026freeocc}, NS-Occ gains more in geometric IoU on ReplicaOcc, while its semantic gains extend across more categories on EmbodiedOcc-ScanNet.

\begin{table}[!htbp]
\occstyle
\caption{ReplicaOcc occupancy prediction (\%). Geo. and Sem. indicate the geometric and semantic annotations required for training. Bold marks the best training-free score in each column.}
\label{tab:replica}
\begin{adjustbox}{max width=\textwidth}
\begin{tabular}{l C{1.55cm} C{0.85cm} c *{8}{c} c}
\toprule
\multirow{2}{*}{\textbf{Method}} & \multicolumn{2}{c}{\textbf{Annotation}} & \multirow{2}{*}{\textbf{IoU}} &
\textbf{ceiling} & \textbf{floor} & \textbf{wall} & \textbf{window} & \textbf{chair} & \textbf{bed} & \textbf{sofa} & \textbf{table} & \multirow{2}{*}{\textbf{mIoU}} \\
\cmidrule(lr){2-3}
& \textbf{Geo.} & \textbf{Sem.} & &
\csq{c_ceiling} & \csq{c_floor} & \csq{c_wall} & \csq{c_window} & \csq{c_chair} & \csq{c_bed} & \csq{c_sofa} & \csq{c_table} & \\
\midrule
\groupheader{13}{Fully supervised learning}
\color{black!72}EmbodiedOcc~\cite{wu2025embodiedocc} & Occupancy & \yes & 22.91 & 0.00 & 0.00 & 0.00 & 0.01 & 0.00 & 0.00 & 0.01 & 0.01 & 0.00 \\
\midrule
\groupheader{13}{Self-supervised learning}
\color{black!85}GaussianOcc~\cite{gan2025gaussianocc} & Poses & \no & 8.71 & 0.00 & 0.00 & 0.00 & 0.00 & 0.00 & 0.00 & 0.00 & 0.00 & 0.00 \\
\color{black!85}GaussTR~\cite{jiang2025gausstr} & Poses & \no & 15.01 & 0.00 & 0.00 & 0.10 & 0.00 & 0.00 & 0.00 & 0.00 & 0.00 & 0.01 \\
\midrule
\groupheader{13}{Training-free}
FreeOcc~\cite{jiang2026freeocc} (RGB-D) & \no & \no & 55.65 & 17.80 & 8.60 & 44.33 & \best{0.02} & 20.76 & \best{16.31} & \best{34.90} & \best{24.48} & 20.90 \\
NS-Occ (RGB-D) & \no & \no & \best{57.74} & \best{26.68} & \best{10.36} & \best{45.19} & 0.00 & \best{21.89} & 14.89 & 33.59 & 22.50 & \best{21.89} \\
\bottomrule
\end{tabular}
\end{adjustbox}
\end{table}

\paragraph{ReplicaOcc.} NS-Occ reaches 57.74\% IoU and 21.89\% mIoU, exceeding FreeOcc by 2.09 and 0.99 percentage points (relative gains of 3.76\% and 4.74\%). The four categories with higher IoU are ceilings, floors, walls and chairs. Ceiling IoU rises from 17.80\% to 26.68\%, contributing 1.11 points to the eight-class mean. Lower scores for beds, sofas and tables offset part of this gain. The larger gain in geometric IoU is consistent with how the two metrics score recovered voxels. By placing Gaussians along inward normals, NIS can recover occupied voxels that receive too little support behind visible surfaces. SGOM can remove false positives where responses overlap in gaps. Both corrections improve geometric IoU, but a recovered voxel counts as a true positive for its class only if its label is also correct.

\begin{table}[!htbp]
\occstyle
\caption{EmbodiedOcc-ScanNet occupancy prediction (\%). Geo. and Sem. indicate the geometric and semantic annotations required for training. Bold marks the best training-free score in each column.}
\label{tab:scannet}
\begin{adjustbox}{max width=\textwidth}
\begin{tabular}{l C{1.55cm} C{0.85cm} c *{11}{c} c}
\toprule
\multirow{2}{*}{\textbf{Method}} & \multicolumn{2}{c}{\textbf{Annotation}} & \multirow{2}{*}{\textbf{IoU}} &
\textbf{ceiling} & \textbf{floor} & \textbf{wall} & \textbf{window} & \textbf{chair} & \textbf{bed} & \textbf{sofa} & \textbf{table} & \textbf{TVs} & \textbf{furniture} & \textbf{objects} & \multirow{2}{*}{\textbf{mIoU}} \\
\cmidrule(lr){2-3}
& \textbf{Geo.} & \textbf{Sem.} & &
\csq{c_ceiling} & \csq{c_floor} & \csq{c_wall} & \csq{c_window} & \csq{c_chair} & \csq{c_bed} & \csq{c_sofa} & \csq{c_table} & \csq{c_tvs} & \csq{c_furniture} & \csq{c_objects} & \\
\midrule
\groupheader{16}{Fully supervised learning}
\color{black!72}TPVFormer~\cite{huang2023tri} & Occupancy & \yes & 35.88 & 1.62 & 30.54 & 12.03 & 13.22 & 35.47 & 51.39 & 49.79 & 25.63 & 3.60 & 43.15 & 16.23 & 25.70 \\
\color{black!72}SurroundOcc~\cite{wei2023surroundocc} & Occupancy & \yes & 37.04 & 12.70 & 31.80 & 22.50 & 22.00 & 29.90 & 44.70 & 36.50 & 24.60 & 11.50 & 34.40 & 18.20 & 26.27 \\
\color{black!72}GaussianFormer~\cite{huang2024gaussianformer} & Occupancy & \yes & 38.02 & 17.00 & 33.60 & 21.50 & 21.70 & 29.40 & 47.80 & 37.10 & 24.30 & 15.50 & 36.20 & 16.80 & 27.36 \\
\color{black!72}EmbodiedOcc~\cite{wu2025embodiedocc} & Occupancy & \yes & 51.52 & 22.70 & 44.60 & 37.40 & 38.00 & 50.10 & 56.70 & 59.70 & 35.40 & 38.40 & 52.00 & 32.90 & 42.53 \\
\color{black!72}EmbodiedOcc++~\cite{wang2025embodiedocc++} & Occupancy & \yes & 52.20 & 27.90 & 43.90 & 38.70 & 40.60 & 49.00 & 57.90 & 59.20 & 36.80 & 37.80 & 53.50 & 34.10 & 43.60 \\
\color{black!72}RoboOcc~\cite{zhang2025roboocc} & Occupancy & \yes & 53.30 & 21.94 & 44.57 & 39.54 & 38.48 & 51.28 & 57.04 & 63.09 & 36.70 & 43.05 & 54.42 & 34.38 & 44.05 \\
\midrule
\groupheader{16}{Self-supervised learning}
\color{black!85}GaussianOcc~\cite{gan2025gaussianocc} & Poses & \no & 10.17 & 3.81 & 5.09 & 2.53 & 2.56 & 3.84 & 10.26 & 9.90 & 5.37 & 0.50 & 2.33 & 1.19 & 4.34 \\
\color{black!85}GaussTR~\cite{jiang2025gausstr} & Poses & \no & 15.63 & 1.20 & 7.78 & 4.29 & 2.67 & 4.52 & 11.27 & 10.95 & 5.31 & 0.90 & 4.21 & 1.34 & 4.95 \\
\midrule
\groupheader{16}{Training-free}
FreeOcc~\cite{jiang2026freeocc} (RGB-D) & \no & \no & 34.40 & 6.56 & 26.46 & 21.69 & 15.15 & 21.02 & 22.09 & 23.61 & \best{15.87} & 7.48 & 8.28 & 6.00 & 15.84 \\
NS-Occ (RGB-D) & \no & \no & \best{36.26} & \best{8.11} & \best{27.55} & \best{22.89} & \best{15.61} & \best{21.62} & \best{24.43} & \best{26.53} & 15.73 & \best{7.89} & \best{9.27} & \best{6.36} & \best{16.91} \\
\bottomrule
\end{tabular}
\end{adjustbox}
\end{table}

\paragraph{EmbodiedOcc-ScanNet.} NS-Occ reaches 36.26\% IoU and 16.91\% mIoU, exceeding FreeOcc by 1.86 and 1.07 percentage points (relative gains of 5.41\% and 6.76\%). IoU improves for ten of the eleven categories. Sofas and beds show the largest gains, rising from 23.61\% to 26.53\% and from 22.09\% to 24.43\%, respectively. Together they account for approximately 0.48 points of the mIoU gain. Viewed from above, sofa cushions and mattresses expose their upper surfaces while much of their thickness remains hidden. NIS carries the class scores of these surfaces inward with each paired Gaussian. When neighboring observations agree on the class, the added support can recover both occupancy and the correct label just beneath the surface.

IoU also improves by 1.55 points for ceilings, 1.20 for walls and 1.09 for floors. On broad planar regions, similar local normals guide neighboring samples in a consistent direction. In narrow gaps between furniture and walls, Gaussian responses from both sides can accumulate even when their class scores disagree. SGOM raises the occupancy threshold in such regions, reducing the risk of labeling empty voxels as wall or furniture.

\subsection{Component ablation}
Table~\ref{tab:ablation} compares seven configurations of NIS and SGOM under two update schedules on 137 ScanNet sequences. We reconstructed each scene independently under all configurations, using the same V100 and matching the frame counts. We rotated the execution order across scenes and computed differences before rounding.

\begin{table}[!htbp]
\centering\footnotesize
\caption{RGB-D component ablation on EmbodiedOcc-ScanNet. Bold marks the best value per metric at the displayed precision. Higher FPS and lower times are better. IoU and mIoU are percentages. Scene time includes reconstruction and evaluation.}
\label{tab:ablation}
\setlength{\tabcolsep}{5pt}
\renewcommand{\arraystretch}{1.08}
\begin{adjustbox}{max width=\textwidth}
\begin{tabular}{*{10}{c}}
\toprule
\multirow{2}{*}{NIS} & \multicolumn{2}{c}{SGOM} & \multirow{2}{*}{Iter. cap} & \multirow{2}{*}{IoU} & \multirow{2}{*}{mIoU} & \multicolumn{2}{c}{FPS} & \multicolumn{2}{c}{Seconds per scene} \\
\cmidrule(lr){2-3}\cmidrule(lr){7-8}\cmidrule(lr){9-10}
& Anchors & Mask & & & & Recon. & End-to-end & Mean & Median \\
\midrule
\yes & -- & -- & 20 & 35.903 & 16.684 & 4.03 & 3.87 & 367.19 & 323.22 \\
-- & -- & \yes & 20 & 35.465 & 16.337 & 4.10 & 3.94 & 360.90 & 320.44 \\
\yes & -- & \yes & 20 & 36.262 & 16.904 & 4.11 & 3.94 & 360.96 & 320.84 \\
\addlinespace[2pt]
-- & \yes & -- & 5 & 35.107 & 16.089 & 4.52 & 4.36 & 325.99 & 280.74 \\
\yes & \yes & -- & 5 & 35.913 & 16.690 & 4.55 & 4.37 & 325.17 & 279.81 \\
-- & \yes & \yes & 5 & 35.460 & 16.313 & \best{4.59} & \best{4.41} & \best{322.73} & 278.55 \\
\yes & \yes & \yes & 5 & \best{36.265} & \best{16.907} & 4.55 & 4.35 & 326.96 & \best{278.21} \\
\bottomrule
\end{tabular}
\end{adjustbox}
\end{table}

\paragraph{Extending coverage.} Under selective updates with the original mask, adding NIS raises IoU from 35.107\% to 35.913\% and mIoU from 16.089\% to 16.690\%. With semantic selection, NIS raises IoU from 35.460\% to 36.265\% and mIoU from 16.313\% to 16.907\%. Equation~\eqref{eq:added} explains why the position of the new Gaussian matters. For a voxel directly behind the surface point, moving the seed along the normal brings its center closer to the voxel than an equally long oblique ray step does. For isotropic Gaussians of equal scale and opacity, this increases the response $h$ at that voxel. When the interior Gaussian matches the local class distribution, the threshold stays fixed and the added response can bring a voxel just below the threshold into the occupied set. This helps explain why the gains from seeding persist after semantic selection.

\paragraph{Filtering occupied voxels.} With NIS enabled, semantic selection improves IoU and mIoU by 0.352 and 0.217 points under selective updates and by 0.359 and 0.219 points under full-window updates. Combining NIS and semantic selection yields the highest IoU and mIoU within each schedule.

NIS limits the lateral displacement of Gaussian centers, but their responses can still extend into nearby free space. Responses from adjacent objects can therefore overlap in a gap even when the centers remain on their respective sides. If the objects support different classes, the peak $q$ falls and the threshold in Eq.~\eqref{eq:threshold} rises. This explains why selection continues to improve the prediction after normal seeding. Section~\ref{sec:labelablation} examines the separate role of the class vote.

\subsection{Effect of sampling direction}
To isolate the effect of seed placement, we held the pixel stride, depth continuity test and offset length fixed and varied the direction of the added sample (Table~\ref{tab:direction}). The ray variant followed the direction used in GPOcc~\cite{zhou2026generalizing}. NIS used the local normal wherever its orientation was defined. The dual variant allowed both samples at the same pixel. All three used 20 full-window iterations and the original G2O rule.

\begin{table}[htbp]
\centering\small
\caption{Sampling direction on EmbodiedOcc-ScanNet with the original occupancy rule. The NIS-only row uses the full-window results without the semantic mask from Table~\ref{tab:ablation}. IoU and mIoU are percentages. Bold marks the best value per metric.}
\label{tab:direction}
\begin{tabular}{cccc}
\toprule
\multicolumn{2}{c}{Additional samples} & \multicolumn{2}{c}{EmbodiedOcc-ScanNet}\\
\cmidrule(lr){1-2}\cmidrule(lr){3-4}
Ray & NIS & IoU & mIoU \\
\midrule
\yes & -- & 35.658 & 16.420 \\
-- & \yes & 35.903 & 16.684 \\
\yes & \yes & \best{35.945} & \best{16.707} \\
\bottomrule
\end{tabular}
\end{table}

With one additional sample, normal seeding improves IoU and mIoU over ray sampling by 0.245 and 0.264 points. Equations~\eqref{eq:raystep} and~\eqref{eq:drift} explain the geometric difference. At oblique angles, only $\delta\cos\theta$ of the ray step extends inward, and the tangential component can carry the Gaussian and its class scores across a boundary. Normal seeding preserves the full inward offset $\delta$ and removes this lateral displacement. Near normal incidence, the two positions nearly coincide, so a second sample primarily reinforces an already covered region. Sampling in both directions achieves the highest scores but adds only 0.042 and 0.023 points over normal seeding alone. We therefore use one normal sample per eligible pixel.

The advantage of normal seeding depends on the local geometry. If the estimated normal deviates from the true normal by $\varepsilon$, the sample shifts by $\delta\sin\varepsilon$ in the true tangent plane. For acute angles this is less than the ray displacement whenever $\varepsilon<\theta$. Near a depth discontinuity, a normal estimated across two surfaces can violate this condition. The depth continuity test excludes such neighborhoods. On a thin partition, even a correctly oriented step can cross the opposite face if it exceeds the local thickness. The $8$\,cm cap limits this risk.

\subsection{Efficiency of selective updates}
\paragraph{Gaussian update time.}
Table~\ref{tab:efficiency} compares full-window and selective updates before and after adding interior Gaussians. We synchronized the V100 before and after each update and summed the durations within each scene. Timing covered window assembly, semantic inference on cache misses, optimization and parameter writeback. Each configuration required 2,018 updates across the 137 EmbodiedOcc-ScanNet sequences.

\begin{table}[!htbp]
\centering\small
\caption{Online Gaussian update time and speedup. Base uses surface Gaussians and full-window optimization. +NIS adds interior Gaussians and +Fast enables selective updates. Speedup is relative to full-window optimization with the same initialization. All rows use the original occupancy rule. Bold marks the best value per metric and dataset.}
\label{tab:efficiency}
\setlength{\tabcolsep}{4.3pt}
\renewcommand{\arraystretch}{1.12}
\begin{adjustbox}{max width=\textwidth}
\begin{tabular}{ll*{5}{c}}
\toprule
\multirow{2}{*}{Dataset} & \multirow{2}{*}{Update} & \multicolumn{2}{c}{Online SGOM} & \multicolumn{3}{c}{Gaussian update time} \\
\cmidrule(lr){3-4}\cmidrule(lr){5-7}
& & Anchor selection and caching & Iter. cap & ms/update & s/scene & Speedup \\
\midrule
\multirow{4}{*}{ReplicaOcc} & Base & -- & 20 & 6803.58 & 73.14 & 1.00$\times$ \\
 & +Fast & \yes & 5 & 2872.02 & 30.87 & \best{2.37}$\times$ \\
 & +NIS & -- & 20 & 6061.01 & 65.16 & 1.00$\times$ \\
 & +NIS +Fast & \yes & 5 & \best{2724.04} & \best{29.28} & 2.23$\times$ \\
\midrule
\multirow{4}{*}{\shortstack[l]{EmbodiedOcc-\\ScanNet}} & Base & -- & 20 & 6654.86 & 98.03 & 1.00$\times$ \\
 & +Fast & \yes & 5 & 2585.79 & 38.09 & \best{2.57}$\times$ \\
 & +NIS & -- & 20 & 6119.96 & 90.15 & 1.00$\times$ \\
 & +NIS +Fast & \yes & 5 & \best{2463.88} & \best{36.29} & 2.48$\times$ \\
\bottomrule
\end{tabular}
\end{adjustbox}
\end{table}

The full-window policy optimizes up to ten recent keyframes for 20 iterations. The selective policy (Fast) caches and indexes anchors, selects keyframes using Eq.~\eqref{eq:active} and runs at most five iterations. Caching avoids rebuilding unchanged anchors, and the iteration cap limits computation even when the spatial query covers the entire window. Inactive anchors retain their optimized parameters, so all valid keyframes can contribute at export.

\paragraph{Effect of interior Gaussians on update time.}
On surface-only maps, +Fast speeds up Gaussian updates by $2.37\times$ on ReplicaOcc and $2.57\times$ on EmbodiedOcc-ScanNet. To limit the cost of optimizing the expanded map, we cache surface ray directions across iterations. On both datasets, +NIS had a lower mean time per update than Base. With NIS enabled, selective updates reduce the mean update time per scene from 65.16 to 29.28 seconds on ReplicaOcc ($2.23\times$) and from 90.15 to 36.29 seconds on EmbodiedOcc-ScanNet ($2.48\times$).

With both NIS and the semantic mask $M_1$ enabled, selective updates reduced the mean cumulative update time per scene on EmbodiedOcc-ScanNet from 89.57 to 36.40 seconds, a reduction of 59.4\% ($2.46\times$ speedup). Table~\ref{tab:ablation} shows that this change in update policy preserved both IoU and mIoU.

\paragraph{End-to-end throughput.}
With NIS and $M_1$ enabled, selective updates increased end-to-end throughput from 3.94 to 4.35 frames per second on EmbodiedOcc-ScanNet (10.4\%, Table~\ref{tab:ablation}). We divided the total frame count by the combined reconstruction and evaluation time across scenes, excluding data prefetch and result transfer. Tracking, map export and offline evaluation also contribute to this total, so the throughput gain is smaller than the speedup in Gaussian updates.

\subsection{Separating occupancy selection from label assignment}
\label{sec:labelablation}
On the 137 EmbodiedOcc-ScanNet sequences, we examine how semantic evidence affects two decisions in NIS maps. The first is whether to retain a voxel, and the second is which class to assign to it. Table~\ref{tab:readout} reports geometric IoU for each mask from the full-window ablation and semantic mIoU for the labeling rules. Using the factorization of SplatSSC~\cite{qian2026splatssc}, we test whether the same joint probability $p q_k$ should also determine the label of a retained voxel.

\begin{table}[htbp]
\centering\small
\caption{Occupancy selection and class assignment with NIS. $M_0$ is the original geometric mask and $M_1$ is the joint-probability mask in Eq.~\eqref{eq:mask}. Bold marks the best score in each column.}
\label{tab:readout}
\begin{tabular}{clcc}
\toprule
Mask & Class assignment & IoU (\%) & mIoU (\%) \\
\midrule
$M_0$ & Opacity-weighted vote & 35.903 & 16.684 \\
$M_1$ & Maximum joint probability & \best{36.262} & 14.499 \\
$M_1$ & Opacity-weighted vote & \best{36.262} & \best{16.904} \\
\bottomrule
\end{tabular}
\end{table}

\paragraph{Effect of the mask.} With opacity-weighted voting, replacing $M_0$ with $M_1$ raises IoU from 35.903\% to 36.262\% and mIoU from 16.684\% to 16.904\%. Equation~\eqref{eq:threshold} explains which voxels the filter removes. When neighboring Gaussians favor different classes, the peak class probability falls and a voxel needs stronger geometric support to remain occupied. Applying both masks to the same NIS maps shows that 78.4\% of the removed voxels were false positives. The filter thus removes many spurious predictions while preserving the class votes on retained voxels.

\paragraph{Effect of the class vote.} To isolate the effect of labeling, we held the NIS map and $M_1$ fixed for each sequence. Opacity-weighted voting outperformed maximum joint probability in 114 of 137 sequences and raised dataset mIoU by approximately 2.4 percentage points. The two rules differ in how they weight nearby Gaussians. In Eq.~\eqref{eq:cond}, a narrow Gaussian can dominate the density mixture even at low opacity. The vote in Eq.~\eqref{eq:geo} accounts for opacity when combining the original class scores. This distinction explains why SGOM uses the peak joint probability to select voxels and an opacity-weighted vote to label them.

The query vocabulary can also affect occupancy boundaries. Splitting one class into two synonyms can divide its probability mass, lowering the peak $q$ and raising the occupancy threshold. A boundary voxel may then change from occupied to empty on an unchanged map. We keep the vocabulary fixed within each dataset to ensure a common class partition across comparisons.

\subsection{Qualitative comparison}
\begin{figure}[htbp]
    \centering
    \subcaptionbox{Scene\label{panel:scene}}{\includegraphics[width=.192\linewidth]{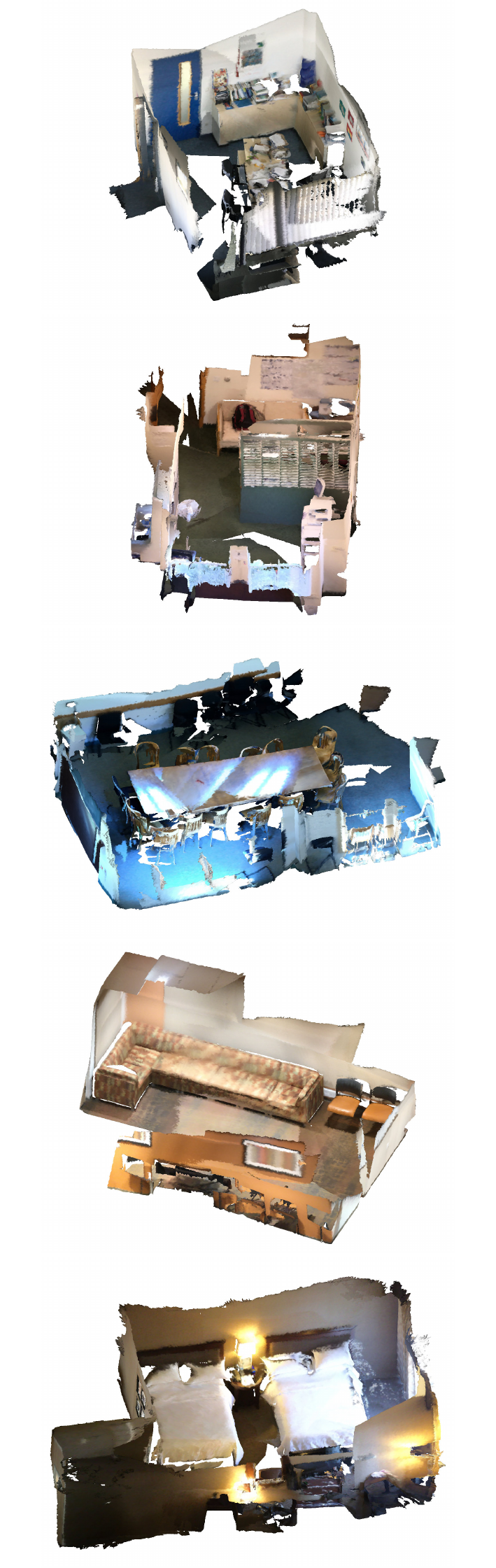}}\hfill
    \subcaptionbox{GT\label{panel:gt}}{\includegraphics[width=.16\linewidth]{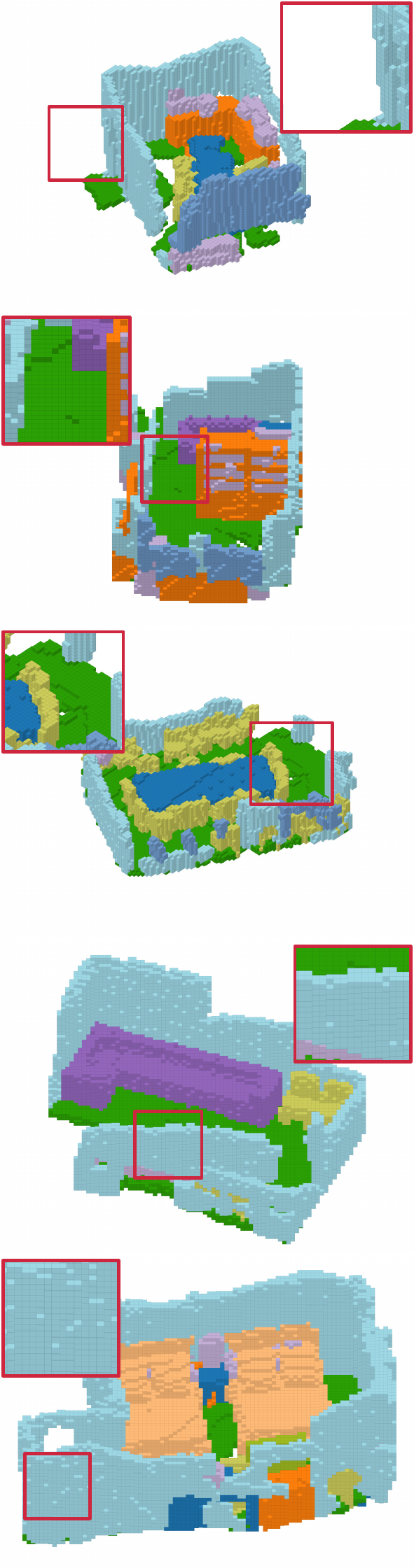}}\hfill
    \subcaptionbox{FreeOcc\label{panel:freeocc}}{\includegraphics[width=.16\linewidth]{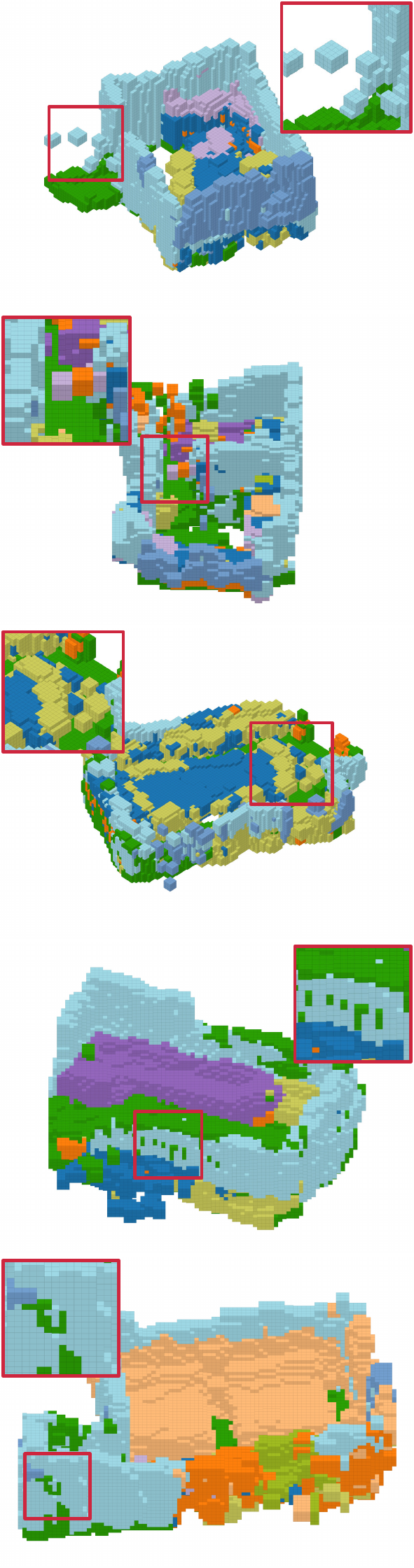}}\hfill
    \subcaptionbox{+NIS\label{panel:nis}}{\includegraphics[width=.16\linewidth]{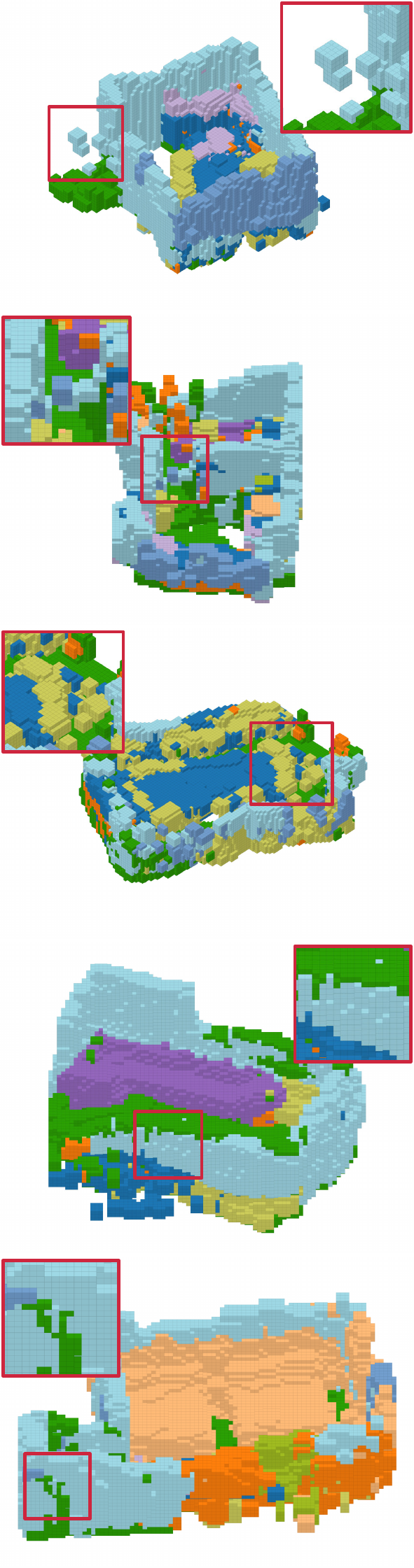}}\hfill
    \subcaptionbox{+SGOM\label{panel:sgom}}{\includegraphics[width=.16\linewidth]{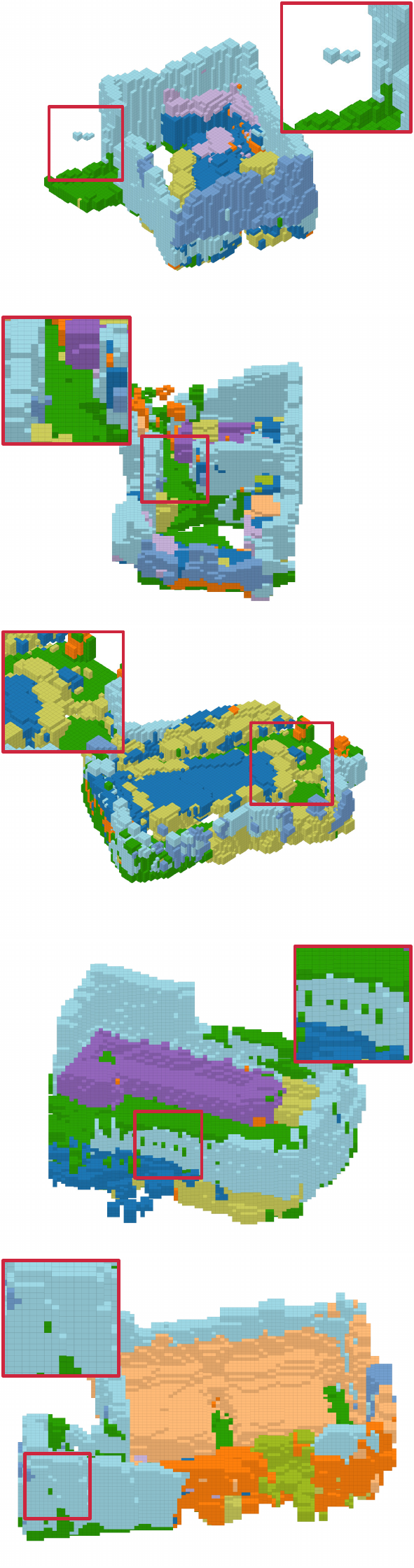}}\hfill
    \subcaptionbox{NS-Occ\label{panel:inwardocc}}{\includegraphics[width=.16\linewidth]{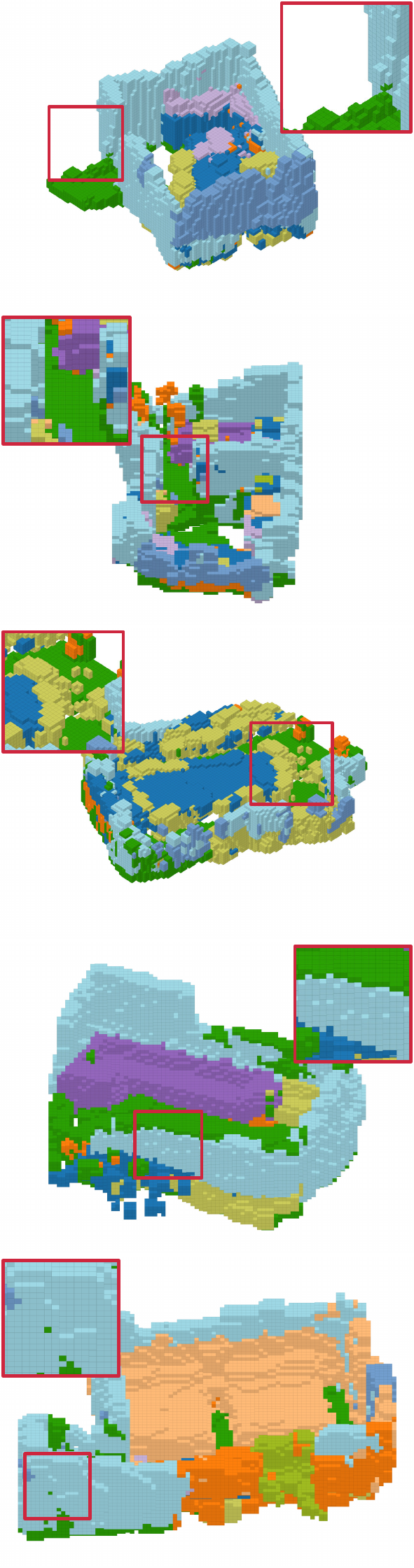}}
    \caption{Semantic occupancy on five EmbodiedOcc-ScanNet scenes. (a) Reconstructed scene. (b) Voxel ground truth. (c) Our FreeOcc reproduction. (d,e) FreeOcc with NIS or SGOM alone, respectively. (f) NS-Occ with both modules. The insets magnify the same region across the five occupancy views in each row. From top to bottom, the scene IDs (without the prefix scene) are 0369\_00, 0593\_00, 0291\_01, 0027\_01 and 0006\_02.}
    \label{fig:6}
\end{figure}

Figure~\ref{fig:6} compares five ScanNet scenes from the same viewpoint across methods. The marked regions highlight two spatial effects that aggregate IoU cannot distinguish. The first three rows show whether a prediction preserves free space near an object. The last two show whether it maintains a continuous wall. Appendix~\ref{app:vis} presents additional scenes and a visual ablation of SGOM.

\paragraph{Free space near objects.}
The two predictions with SGOM recover a strip of floor through the passage in row 2, where FreeOcc predicts furniture. The same pattern appears beside the chairs in row 3, although some chair voxels remain in the gap. Row 1 shows the effect outside the room. SGOM reduces the isolated wall clusters on the left, and the combined prediction clears the marked region.

\paragraph{Wall continuity.} The last two rows show why both operations matter. In row 4, the front wall remains fragmented with SGOM alone. Both predictions with NIS close most of the gaps. In row 5, a patch of floor labels persists on the lower left wall with NIS alone and shrinks in both predictions with SGOM. The combined prediction improves wall continuity in both marked regions relative to FreeOcc.

\FloatBarrier
\section{Conclusion}
We presented NS-Occ, a training-free method for open-vocabulary 3D occupancy prediction from RGB-D sequences. Normal-Guided Interior Seeding (NIS) places a second Gaussian along the local inward normal to extend coverage behind visible surfaces while limiting lateral displacement at oblique angles. Selective Gaussian Occupancy Mapping (SGOM) reuses optimized parameters and selects keyframes by proximity and changes in their state. It uses class concentration to suppress spurious occupancy in gaps while preserving the original class vote. NS-Occ improves geometric IoU and semantic mIoU over the published FreeOcc RGB-D results on both ReplicaOcc and EmbodiedOcc-ScanNet. Ablations show that normal seeding and semantic selection yield complementary gains and that selective updates reduce Gaussian update time on ScanNet while maintaining prediction accuracy.

\paragraph{Limitations and future work.}
Although NS-Occ improves coverage inside objects and reduces false occupancy in the gaps between them, it still has some limitations.
Specifically, NIS sets the seeding distance from the measured depth without accounting for local object thickness. On thin structures, this distance can place a Gaussian beyond the opposite surface.
SGOM is also sensitive to the query vocabulary. Including several synonyms for the same object can split the probability mass across labels, lowering the peak class probability and raising the occupancy threshold.
Finally,
the absence of direct 3D supervision limits the accuracy of training-free semantic occupancy prediction. Geometrically, errors in estimated camera poses lead to spatial misalignment across views. Semantically, inconsistent predictions from 2D vision-language models introduce conflicting class evidence into the 3D map.
We hope that NS-Occ can inspire more explorations in training-free open-vocabulary occupancy prediction.

\section*{Acknowledgment}
This work was supported by the National Natural Science Foundation of China (No. 62502321).

\appendix
\counterwithin{figure}{section}
\section{Implementation details}
\label{app:implementation}
We ran each experiment on a single NVIDIA Tesla V100 GPU.

\subsection{Gaussian initialization}
We initialize each surface Gaussian with a scale of $1$\,cm along each axis and an opacity of $0.999$. NIS samples candidates at a stride of two pixels along both axes of the mapping grid. Each interior Gaussian inherits the orientation and current scales of its surface partner and starts with an opacity of $0.35$.

To avoid normalizing a near-zero vector in Eq.~\eqref{eq:normal}, we first check that $\|\mathbf m\|>10^{-6}$. We then require $|\mathbf m^\top\mathbf r|/\|\mathbf m\|>10^{-6}$ because a ray nearly parallel to the tangent plane gives an unreliable sign for the normal. If either test fails, we retain only the surface Gaussian at that pixel.

\subsection{Selective Gaussian optimization}
We use Adam with learning rates of $10^{-3}$ for log scales and $10^{-5}$ for opacity logits. At the start of each update, we retain the fitted Gaussian parameters and reset both Adam moments to zero ($\beta_1=0.9$, $\beta_2=0.999$, $\epsilon=10^{-15}$).

Changes to calibration, pose, depth, masks or Gaussian attributes trigger an anchor rebuild and a refresh of its spatial block index. We write the fitted parameters of surface and interior Gaussians separately in source pixel order. During a rebuild, we retrieve parameters by keyframe and source pixel $(t,u)$ so that changes in the validity of other pixels preserve this correspondence. We reinitialize the parameters if the keyframe timestamp or grid dimensions change.

\clearpage
\section{Additional qualitative results}
\label{app:vis}
\subsection{More qualitative comparisons}
\begin{figure}[htbp]
    \centering
    \subcaptionbox{Scene}{\includegraphics[width=.192\linewidth]{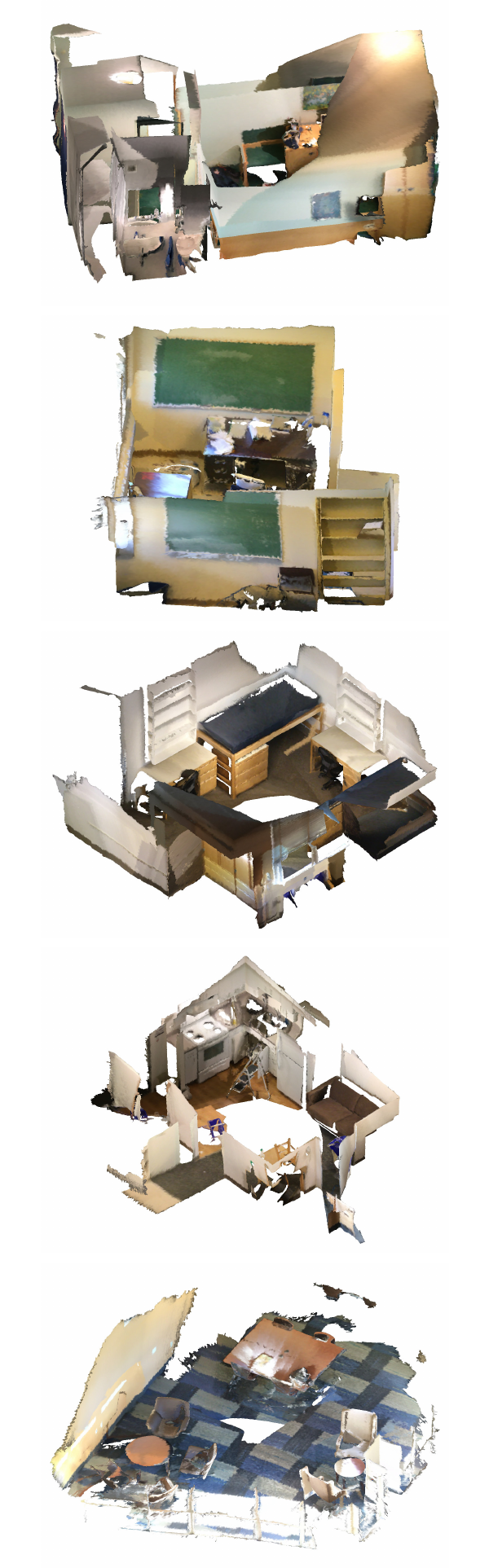}}\hfill
    \subcaptionbox{GT}{\includegraphics[width=.16\linewidth]{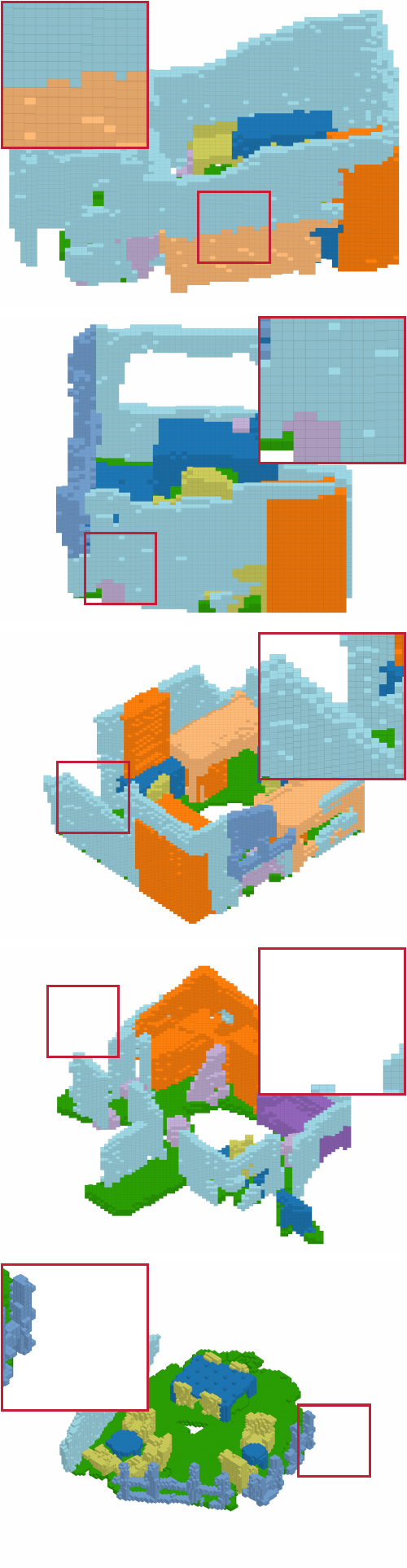}}\hfill
    \subcaptionbox{FreeOcc}{\includegraphics[width=.16\linewidth]{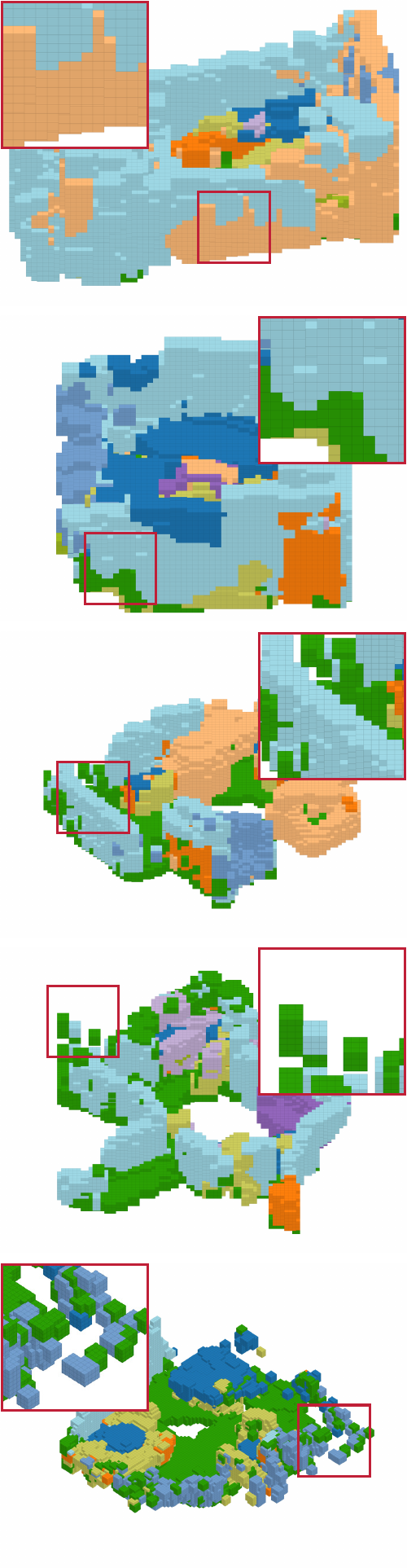}}\hfill
    \subcaptionbox{+NIS}{\includegraphics[width=.16\linewidth]{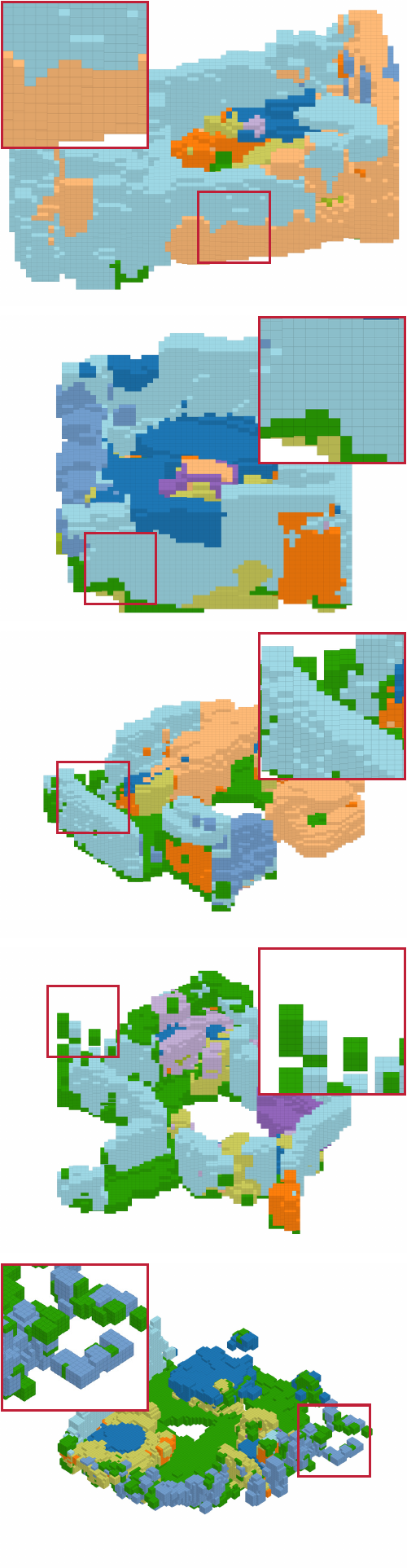}}\hfill
    \subcaptionbox{+SGOM}{\includegraphics[width=.16\linewidth]{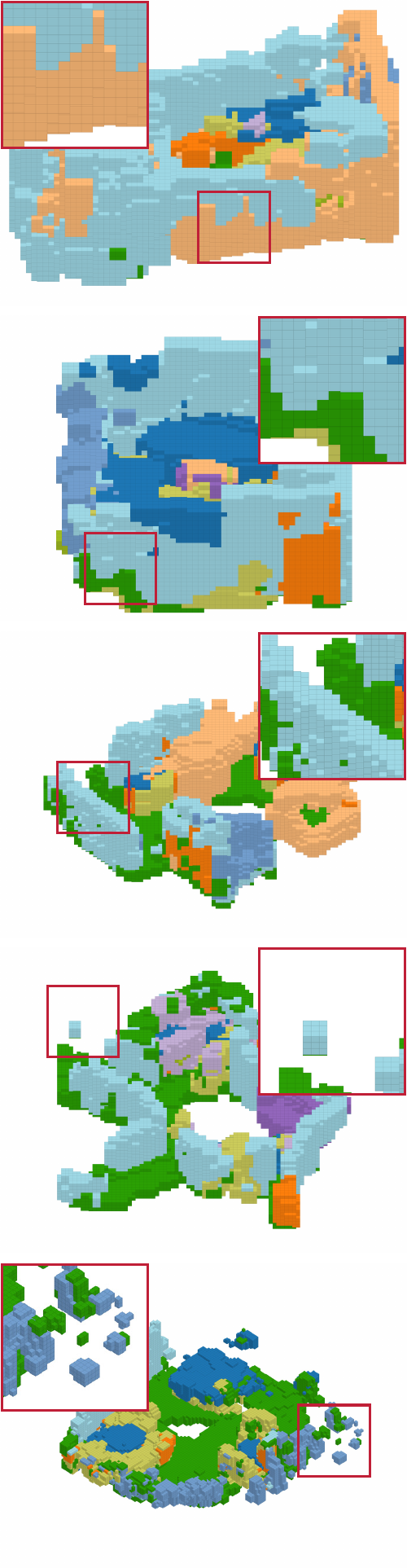}}\hfill
    \subcaptionbox{NS-Occ}{\includegraphics[width=.16\linewidth]{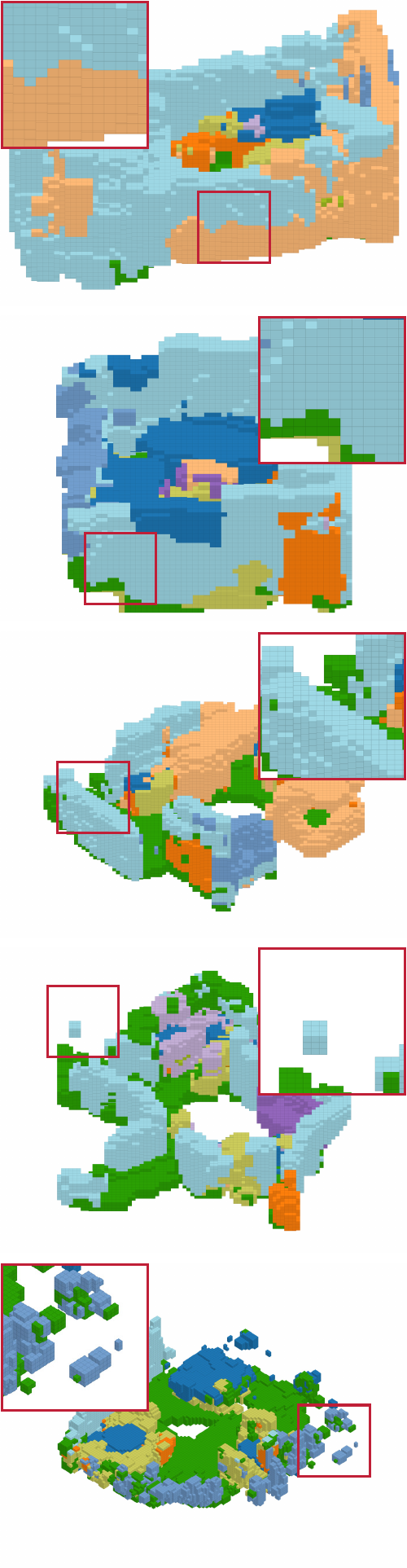}}
    \caption{More qualitative comparisons on EmbodiedOcc-ScanNet. Columns follow Fig.~\ref{fig:6}. From top to bottom, the ScanNet scene IDs (without the prefix scene) are 0046\_01, 0089\_01, 0223\_01, 0540\_02 and 0572\_01. Insets show the same region across columns (b)--(f).}
    \label{fig:more}
\end{figure}

Figure~\ref{fig:more} shows five additional ScanNet scenes. In rows 1--3, the predictions with NIS recover more of the light blue wall where FreeOcc assigns other classes. In rows 4 and 5, SGOM reduces clusters of voxels beyond the scene boundary. Some isolated voxels remain in the last row.

\clearpage
\subsection{Visual ablation of SGOM}
\begin{figure}[htbp]
    \centering
    \subcaptionbox{Scene}{\includegraphics[width=.192\linewidth]{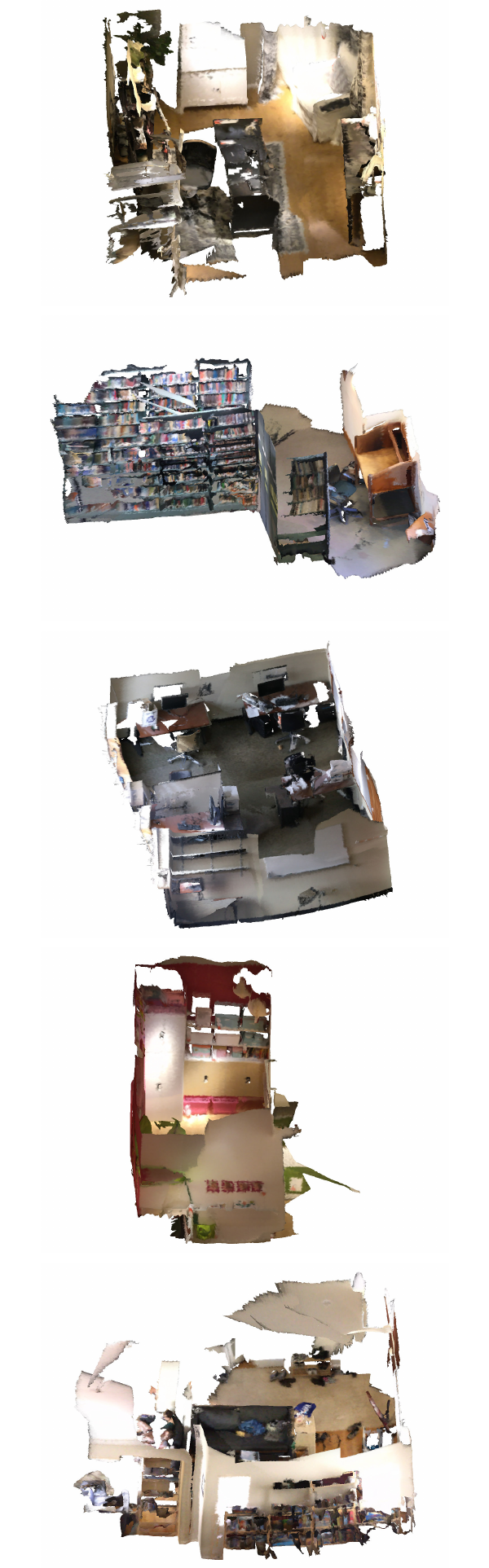}}\hfill
    \subcaptionbox{GT}{\includegraphics[width=.16\linewidth]{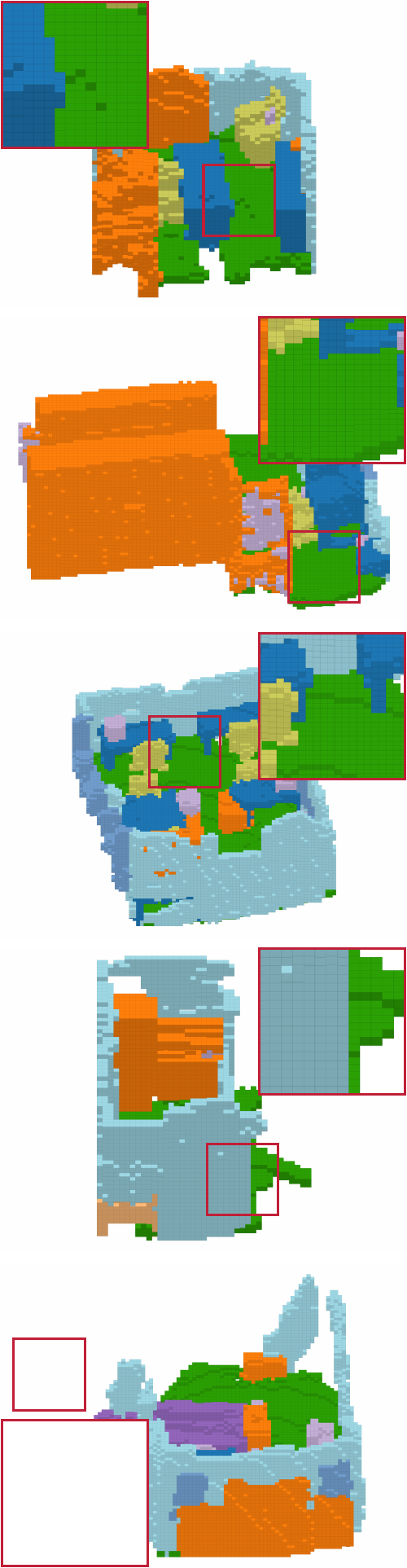}}\hfill
    \subcaptionbox{NIS}{\includegraphics[width=.16\linewidth]{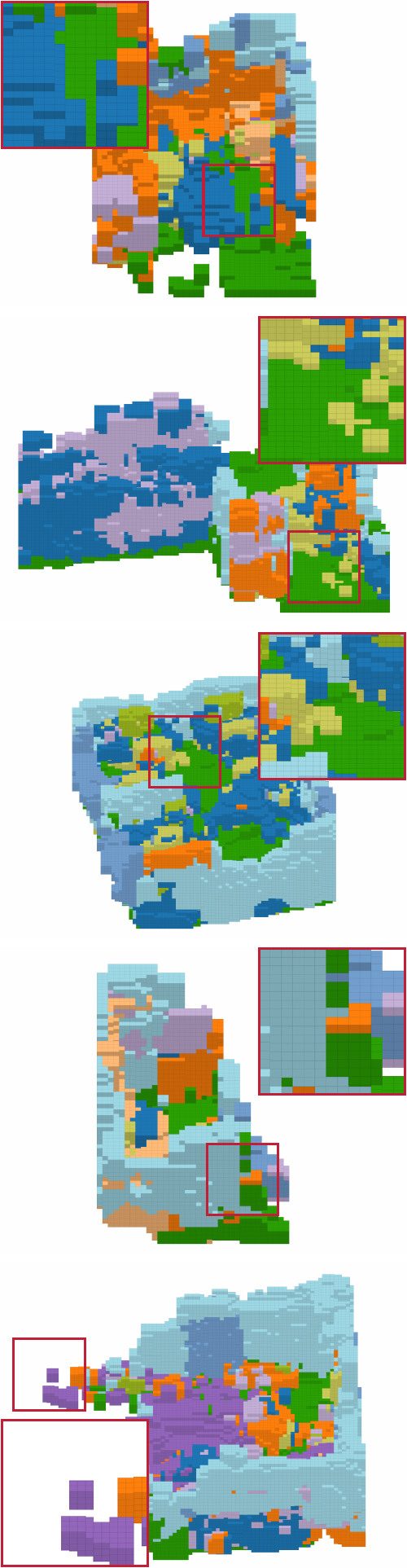}}\hfill
    \subcaptionbox{+Online}{\includegraphics[width=.16\linewidth]{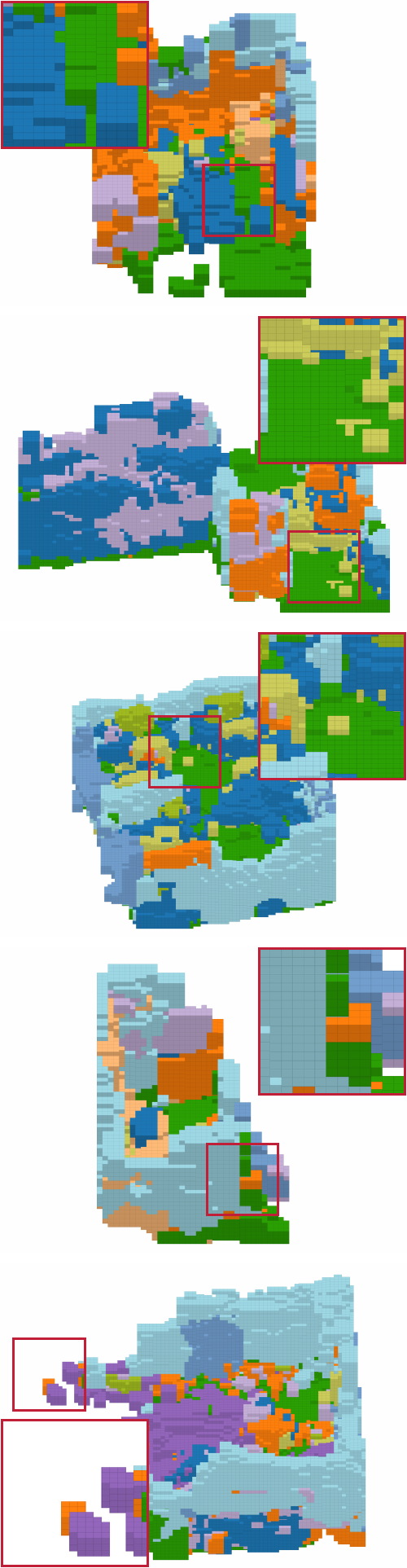}}\hfill
    \subcaptionbox{+Mask}{\includegraphics[width=.16\linewidth]{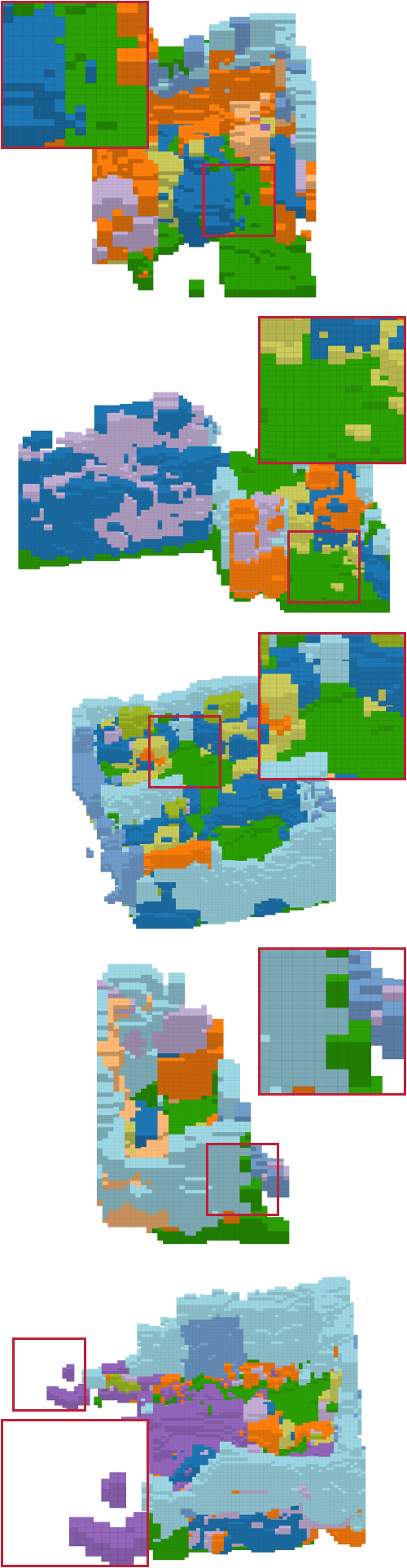}}\hfill
    \subcaptionbox{NS-Occ}{\includegraphics[width=.16\linewidth]{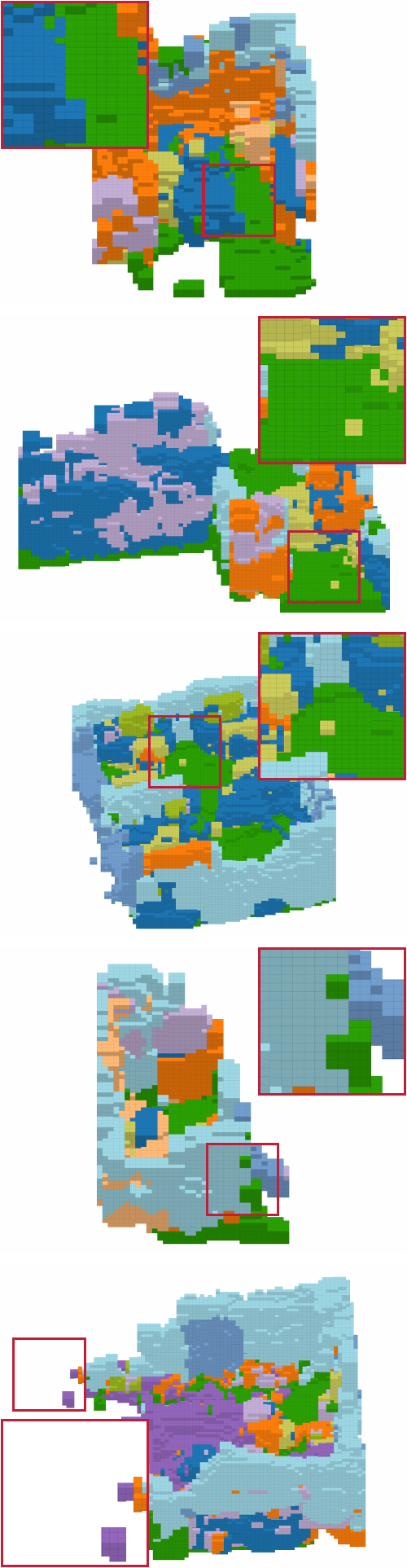}}
    \caption{SGOM ablation with NIS enabled. (c) Full window. (d) Selective updates. (e) Full window with the semantic mask. (f) Selective updates with the mask. Rows show 0272\_01, 0666\_00, 0505\_03, 0577\_00 and 0203\_02.}
    \label{fig:ab-vis}
\end{figure}

Figure~\ref{fig:ab-vis} holds NIS fixed. Columns (c,e) use 20 full-window iterations and (d,f) use up to five iterations on selected anchors. Comparing (c) with (e) and (d) with (f) isolates the mask within each schedule. In rows 1--3, both masked predictions expose more floor. In row 4, both remove the orange patch beside the wall. In row 5, the combined prediction leaves fewer isolated voxels than either operation alone.

\FloatBarrier

\section*{Declaration of generative AI and AI-assisted technologies in the manuscript preparation process}
During the preparation of this work, the authors used ChatGPT to polish the language and improve the readability of the manuscript. After using this tool, the authors reviewed and edited the content as needed and take full responsibility for the content of the published article.

\bibliographystyle{unsrtnat}
\bibliography{references}

@inproceedings{jiang2026freeocc,
  title     = {{FreeOcc}: Training-Free Embodied Open-Vocabulary Occupancy Prediction},
  author    = {Jiang, Zeyu and Zhou, Changqing and Zuo, Xingxing and Chen, Changhao},
  booktitle = {Robotics: Science and Systems (RSS)},
  year      = {2026}
}

@inproceedings{wu2025embodiedocc,
  title={{EmbodiedOcc}: Embodied {3D} occupancy prediction for vision-based online scene understanding},
  author={Wu, Yuqi and Zheng, Wenzhao and Zuo, Sicheng and Huang, Yuanhui and Zhou, Jie and Lu, Jiwen},
  booktitle={2025 IEEE/CVF International Conference on Computer Vision (ICCV)},
  pages={26360--26370},
  year={2025},
  organization={IEEE}
}

@article{kerbl20233d,
  title={{3D} {Gaussian} splatting for real-time radiance field rendering},
  author={Kerbl, Bernhard and Kopanas, Georgios and Leimk{\"u}hler, Thomas and Drettakis, George},
  journal={ACM Trans. Graph.},
  volume={42},
  number={4},
  pages={139:1--139:14},
  year={2023}
}

@inproceedings{zhou2026generalizing,
  title={Generalizing Visual Geometry Priors to Sparse {Gaussian} Occupancy Prediction},
  author={Zhou, Changqing and Luo, Yueru and Chen, Changhao},
  booktitle={Proceedings of the IEEE/CVF Conference on Computer Vision and Pattern Recognition},
  pages={28578--28587},
  year={2026}
}

@inproceedings{qian2026splatssc,
  title={{SplatSSC}: Decoupled depth-guided {Gaussian} splatting for semantic scene completion},
  author={Qian, Rui and Cao, Haozhi and Deng, Tianchen and Yuan, Shenghai and Xie, Lihua},
  booktitle={Proceedings of the AAAI Conference on Artificial Intelligence},
  volume={40},
  pages={8520--8528},
  year={2026}
}

@inproceedings{huang2023tri,
  title={Tri-perspective view for vision-based {3D} semantic occupancy prediction},
  author={Huang, Yuanhui and Zheng, Wenzhao and Zhang, Yunpeng and Zhou, Jie and Lu, Jiwen},
  booktitle={2023 IEEE/CVF Conference on Computer Vision and Pattern Recognition (CVPR)},
  pages={9223--9232},
  year={2023},
  organization={IEEE}
}

@inproceedings{wei2023surroundocc,
  title={{SurroundOcc}: Multi-camera {3D} occupancy prediction for autonomous driving},
  author={Wei, Yi and Zhao, Linqing and Zheng, Wenzhao and Zhu, Zheng and Zhou, Jie and Lu, Jiwen},
  booktitle={2023 IEEE/CVF International Conference on Computer Vision (ICCV)},
  pages={21672--21683},
  year={2023},
  organization={IEEE}
}

@inproceedings{huang2024gaussianformer,
  title={{GaussianFormer}: Scene as {Gaussians} for vision-based {3D} semantic occupancy prediction},
  author={Huang, Yuanhui and Zheng, Wenzhao and Zhang, Yunpeng and Zhou, Jie and Lu, Jiwen},
  booktitle={European Conference on Computer Vision},
  pages={376--393},
  year={2024},
  organization={Springer}
}

@inproceedings{wang2025embodiedocc++,
  title={{EmbodiedOcc++}: Boosting embodied {3D} occupancy prediction with plane regularization and uncertainty sampler},
  author={Wang, Hao and Wei, Xiaobao and Zhang, Xiaoan and Li, Jianing and Bai, Chengyu and Li, Ying and Lu, Ming and Zheng, Wenzhao and Zhang, Shanghang},
  booktitle={Proceedings of the 33rd ACM International Conference on Multimedia},
  pages={925--934},
  year={2025}
}

@article{zhang2025roboocc,
  title={{RoboOcc}: Enhancing the geometric and semantic scene understanding for robots},
  author={Zhang, Zhang and Zhang, Qiang and Cui, Wei and Shi, Shuai and Guo, Yijie and Han, Gang and Zhao, Wen and Ren, Hengle and Xu, Renjing and Tang, Jian},
  journal={arXiv preprint arXiv:2504.14604},
  year={2025}
}

@inproceedings{gan2025gaussianocc,
  title={{GaussianOcc}: Fully self-supervised and efficient {3D} occupancy estimation with {Gaussian} splatting},
  author={Gan, Wanshui and Liu, Fang and Xu, Hongbin and Mo, Ningkai and Yokoya, Naoto},
  booktitle={2025 IEEE/CVF International Conference on Computer Vision (ICCV)},
  pages={28980--28990},
  year={2025},
  organization={IEEE}
}

@inproceedings{jiang2025gausstr,
  title={{GaussTR}: Foundation model-aligned {Gaussian} transformer for self-supervised {3D} spatial understanding},
  author={Jiang, Haoyi and Liu, Liu and Cheng, Tianheng and Wang, Xinjie and Lin, Tianwei and Su, Zhizhong and Liu, Wenyu and Wang, Xinggang},
  booktitle={2025 IEEE/CVF Conference on Computer Vision and Pattern Recognition (CVPR)},
  pages={11960--11970},
  year={2025},
  organization={IEEE}
}

@inproceedings{shi2025harnessing,
  title={Harnessing vision foundation models for high-performance, training-free open vocabulary segmentation},
  author={Shi, Yuheng and Dong, Minjing and Xu, Chang},
  booktitle={2025 IEEE/CVF International Conference on Computer Vision (ICCV)},
  pages={23487--23497},
  year={2025},
  organization={IEEE}
}

@inproceedings{huang2025gaussianformer,
  title={{GaussianFormer-2}: Probabilistic {Gaussian} superposition for efficient {3D} occupancy prediction},
  author={Huang, Yuanhui and Thammatadatrakoon, Amonnut and Zheng, Wenzhao and Zhang, Yunpeng and Du, Dalong and Lu, Jiwen},
  booktitle={2025 IEEE/CVF Conference on Computer Vision and Pattern Recognition (CVPR)},
  pages={27477--27486},
  year={2025},
  organization={IEEE}
}

@inproceedings{matsuki2024gaussian,
  title={{Gaussian} splatting {SLAM}},
  author={Matsuki, Hidenobu and Murai, Riku and Kelly, Paul HJ and Davison, Andrew J},
  booktitle={2024 IEEE/CVF Conference on Computer Vision and Pattern Recognition (CVPR)},
  pages={18039--18048},
  year={2024},
  organization={IEEE}
}

@inproceedings{keetha2024splatam,
  title={{SplaTAM}: Splat, track \& map {3D} {Gaussians} for dense {RGB-D} {SLAM}},
  author={Keetha, Nikhil and Karhade, Jay and Jatavallabhula, Krishna Murthy and Yang, Gengshan and Scherer, Sebastian and Ramanan, Deva and Luiten, Jonathon},
  booktitle={2024 IEEE/CVF Conference on Computer Vision and Pattern Recognition (CVPR)},
  pages={21357--21366},
  year={2024},
  organization={IEEE}
}

@inproceedings{dai2017scannet,
  title={{ScanNet}: Richly-annotated {3D} reconstructions of indoor scenes},
  author={Dai, Angela and Chang, Angel X and Savva, Manolis and Halber, Maciej and Funkhouser, Thomas and Nie{\ss}ner, Matthias},
  booktitle={2017 IEEE Conference on Computer Vision and Pattern Recognition (CVPR)},
  pages={2432--2443},
  year={2017},
  organization={IEEE}
}

@article{straub2019replica,
  title={The {Replica} dataset: A digital replica of indoor spaces},
  author={Straub, Julian and Whelan, Thomas and Ma, Lingni and Chen, Yufan and Wijmans, Erik and Green, Simon and Engel, Jakob J and Mur-Artal, Raul and Ren, Carl and Verma, Shobhit and others},
  journal={arXiv preprint arXiv:1906.05797},
  year={2019}
}

@inproceedings{song2017semantic,
  title={Semantic scene completion from a single depth image},
  author={Song, Shuran and Yu, Fisher and Zeng, Andy and Chang, Angel X and Savva, Manolis and Funkhouser, Thomas},
  booktitle={2017 IEEE Conference on Computer Vision and Pattern Recognition (CVPR)},
  pages={190--198},
  year={2017},
  organization={IEEE}
}

@article{teed2021droid,
  title={{DROID-SLAM}: Deep visual {SLAM} for monocular, stereo, and {RGB-D} cameras},
  author={Teed, Zachary and Deng, Jia},
  journal={Advances in Neural Information Processing Systems},
  volume={34},
  pages={16558--16569},
  year={2021}
}

@inproceedings{peng2023openscene,
  title={{OpenScene}: {3D} scene understanding with open vocabularies},
  author={Peng, Songyou and Genova, Kyle and Jiang, Chiyu and Tagliasacchi, Andrea and Pollefeys, Marc and Funkhouser, Thomas},
  booktitle={2023 IEEE/CVF Conference on Computer Vision and Pattern Recognition (CVPR)},
  pages={815--824},
  year={2023},
  organization={IEEE}
}

@inproceedings{lee2026embodiedsplat,
  title={{EmbodiedSplat}: Online feed-forward semantic {3DGS} for open-vocabulary {3D} scene understanding},
  author={Lee, Seungjun and Wang, Zihan and Wang, Yunsong and Lee, Gim Hee},
  booktitle={Proceedings of the IEEE/CVF Conference on Computer Vision and Pattern Recognition},
  pages={23774--23784},
  year={2026}
}

@inproceedings{zhou2026monocular,
  title={Monocular open vocabulary occupancy prediction for indoor scenes},
  author={Zhou, Changqing and Luo, Yueru and Zhang, Han and Jiang, Zeyu and Chen, Changhao},
  booktitle={Proceedings of the IEEE/CVF Conference on Computer Vision and Pattern Recognition},
  year={2026}
}

@inproceedings{hu2026sgad,
  title={{SGAD-SLAM}: splatting {Gaussians} at adjusted depth for better radiance fields in {RGBD} {SLAM}},
  author={Hu, Pengchong and Han, Zhizhong},
  booktitle={Proceedings of the IEEE/CVF Conference on Computer Vision and Pattern Recognition},
  pages={18934--18945},
  year={2026}
}

@inproceedings{park2026s2go,
  title={{S2GO}: Streaming sparse {Gaussian} occupancy},
  author={Park, Jinhyung and Peng, Chensheng and Zheng, Wenzhao and Kitani, Kris and Zhan, Wei and others},
  booktitle={International Conference on Learning Representations},
  volume={2026},
  pages={62911--62932},
  year={2026}
}

@article{niessner2013real,
  title={Real-time {3D} reconstruction at scale using voxel hashing},
  author={Nie{\ss}ner, Matthias and Zollh{\"o}fer, Michael and Izadi, Shahram and Stamminger, Marc},
  journal={ACM Transactions on Graphics (ToG)},
  volume={32},
  number={6},
  pages={1--11},
  year={2013},
  publisher={ACM, New York, NY, USA}
}

@article{umeyama1991least,
  title={Least-squares estimation of transformation parameters between two point patterns},
  author={Umeyama, Shinji},
  journal={IEEE Transactions on Pattern Analysis and Machine Intelligence},
  volume={13},
  number={4},
  pages={376--380},
  year={1991},
  publisher={IEEE}
}

@inproceedings{qian2026tgsformer,
  title={{TGSFormer}: Scalable temporal {Gaussian} splatting for embodied semantic scene completion},
  author={Qian, Rui and Cao, Haozhi and Deng, Tianchen and Hu, Tianxin and Guo, Weixiang and Yuan, Shenghai and Xie, Lihua},
  booktitle={Proceedings of the IEEE/CVF Conference on Computer Vision and Pattern Recognition},
  pages={11881--11890},
  year={2026}
}

@inproceedings{zhang2026test,
  title={Test-time {3D} occupancy prediction},
  author={Zhang, Fengyi and Sun, Xiangyu and Yang, Huitong and Zhang, Zheng and Huang, Zi and Luo, Yadan},
  booktitle={Proceedings of the IEEE/CVF Conference on Computer Vision and Pattern Recognition},
  pages={35691--35701},
  year={2026}
}

@inproceedings{zhai2026onlinepg,
  title={{OnlinePG}: Online Open-Vocabulary Panoptic Mapping with {3D} {Gaussian} Splatting},
  author={Zhai, Hongjia and Zhang, Qi and Pan, Xiaokun and Zhang, Xiyu and Dong, Yitong and Zhang, Huaqi and Xu, Dan and Zhang, Guofeng},
  booktitle={Proceedings of the IEEE/CVF Conference on Computer Vision and Pattern Recognition},
  pages={33269--33279},
  year={2026}
}

@inproceedings{wang2024unleashing,
  title={Unleashing network potentials for semantic scene completion},
  author={Wang, Fengyun and Sun, Qianru and Zhang, Dong and Tang, Jinhui},
  booktitle={2024 IEEE/CVF Conference on Computer Vision and Pattern Recognition (CVPR)},
  pages={10314--10323},
  year={2024},
  organization={IEEE}
}

@article{fang2026dual,
  title={A dual residual transformer architecture for indoor semantic occupancy prediction},
  author={Fang, Shizhang and Zheng, Qi and Wang, Xu},
  journal={Pattern Recognition},
  pages={113667},
  year={2026},
  publisher={Elsevier}
}

@article{zhang2025clip,
  title={{CLIP} prior-guided {3D} open-vocabulary occupancy prediction},
  author={Zhang, Zongkai and Gao, Bin and Ye, Jingrui and Jin, Huan and Jiang, Lihui and Yang, Wenming},
  journal={Pattern Recognition},
  volume={162},
  pages={111347},
  year={2025},
  publisher={Elsevier}
}

@article{lu2025geometry,
  title={Geometry-semantic aware for monocular {3D} Semantic Scene Completion},
  author={Lu, Zonghao and Cao, Bing and Xia, Shuyin and Hu, Qinghua},
  journal={Pattern Recognition},
  volume={158},
  pages={111030},
  year={2025},
  publisher={Elsevier}
}

@article{jiang2026eik,
  title={{EIK-Nav}: Boosting zero-shot object navigation with explicit and implicit knowledge},
  author={Jiang, Botao and Luo, Haonan and Wang, Zihang and Li, Jiahe and Li, Hang and Zheng, Jin and Bai, Xiao},
  journal={Pattern Recognition},
  volume={174},
  pages={112945},
  year={2026},
  publisher={Elsevier}
}

@article{sun2026ov,
  title={{OV-GT3D}: A generalizable open-vocabulary two-stage {3D} detector with dual path distillation},
  author={Sun, Zhihao and Xu, Xiuwei and Fan, Bin and Lu, Jiwen and Liu, Hongmin},
  journal={Pattern Recognition},
  volume={171},
  pages={112156},
  year={2026},
  publisher={Elsevier}
}
\end{document}